%% file: main.tex
\documentclass[10pt]{article}
\usepackage[preprint]{tmlr}

\usepackage{graphicx}
\usepackage{subcaption}
\usepackage{amsfonts}
\usepackage{color}
\usepackage{enumitem}

\usepackage{multirow}
\usepackage{amsthm}
\usepackage{amssymb}
\usepackage[ruled,vlined,linesnumbered]{algorithm2e}
\SetKwComment{Comment}{\(\triangleright\)\ }{}

\SetCommentSty{algcommentstyle}
\usepackage{transparent}
\usepackage{amsmath}
\usepackage{amscd}
\usepackage{mathrsfs}
\usepackage{float}
\usepackage{tcolorbox}
\usepackage{environ}
\usepackage{todonotes}
\usepackage{coffeestains}
\usepackage{subfiles}
\usepackage{mathtools}
\usepackage{tikz}
\usepackage{xcolor}
\usepackage{booktabs}       %
\usepackage{tabularx}       
\usepackage{threeparttable} 

\usepackage[
colorlinks=true,
pdfstartview=FitV,
linkcolor=blue,
citecolor=blue,
urlcolor=blue
]{hyperref}

\usepackage[
capitalize,
nameinlink,
noabbrev
]{cleveref}

\usepackage{caption}
\NewEnviron{killcontents}{}

\newif\ifshowcitations

\newif\ifshowplaceholders

\newif\ifshowcomments

\definecolor{improvegreen}{RGB}{0,128,70}
\definecolor{worsenred}{RGB}{190,40,40}
\newcommand{\better}[1]{\textcolor{improvegreen}{$#1$}}
\newcommand{\worse}[1]{\textcolor{worsenred}{$#1$}}
\newcommand{\imp}[1]{\textcolor{improvegreen}{$\uparrow\,#1/60$}}
\newcommand{\dec}[1]{\textcolor{worsenred}{$\downarrow\,#1/60$}}

\newtheorem{theorem}{Theorem}[section]

\newtheorem{proposition}[theorem]{Proposition}

\theoremstyle{definition}

\theoremstyle{remark}

\input{macros}

\title{Tracing Predicted-Noise Changes for Diffusion Data Attribution}
\author{
    \makebox[\textwidth][c]{\normalfont\bfseries
    Yang Tan, Kushagra Gupta, Jingqi Li,
    Ufuk Topcu, David Fridovich-Keil}\\[5pt]
    \makebox[\textwidth][c]{\normalfont\small
    The University of Texas at Austin}
}

\begin{document}

\maketitle

\begin{abstract}
Diffusion models have become widely used for generative tasks, raising concerns about the copyright and licensing of their training data and motivating the need for efficient data attribution methods to trace their outputs back to individual training samples.
Although methods based on representative set statistics, curvature approximations, and unlearning have been explored for diffusion models, methods that can score individual training samples independently remain less explored. 
Existing methods that trace training samples' contributions across saved checkpoints, such as TracInCP, provide a simple framework for this purpose by accumulating first-order estimates of each sample's influence along the training process.
However, existing TracInCP implementations for diffusion models use training loss as the counterfactual target, which can obscure changes in noise-prediction behavior when different predictions yield similar loss values.
Prior work in other attribution frameworks suggests that noise-prediction behavior is a more suitable target, but requires Hessian approximations and reference-set statistics.
Building on this insight, we introduce Predicted-noise INfluence Tracing (PINT), which extends TracInCP to attribute changes in predicted noise while retaining sample-wise separability and avoiding Hessian inversion.
Across a synthetic dataset constructed to illustrate how training loss can obscure changes in the denoising trajectory and multiple public datasets, PINT outperforms the evaluated baselines in Linear Datamodeling Score and counterfactual top-$K$ removal experiments. 
\end{abstract}


\begin{figure}[H]
    \centering
    \begin{minipage}{0.85\textwidth}
        \centering
        \includegraphics[width=\linewidth]{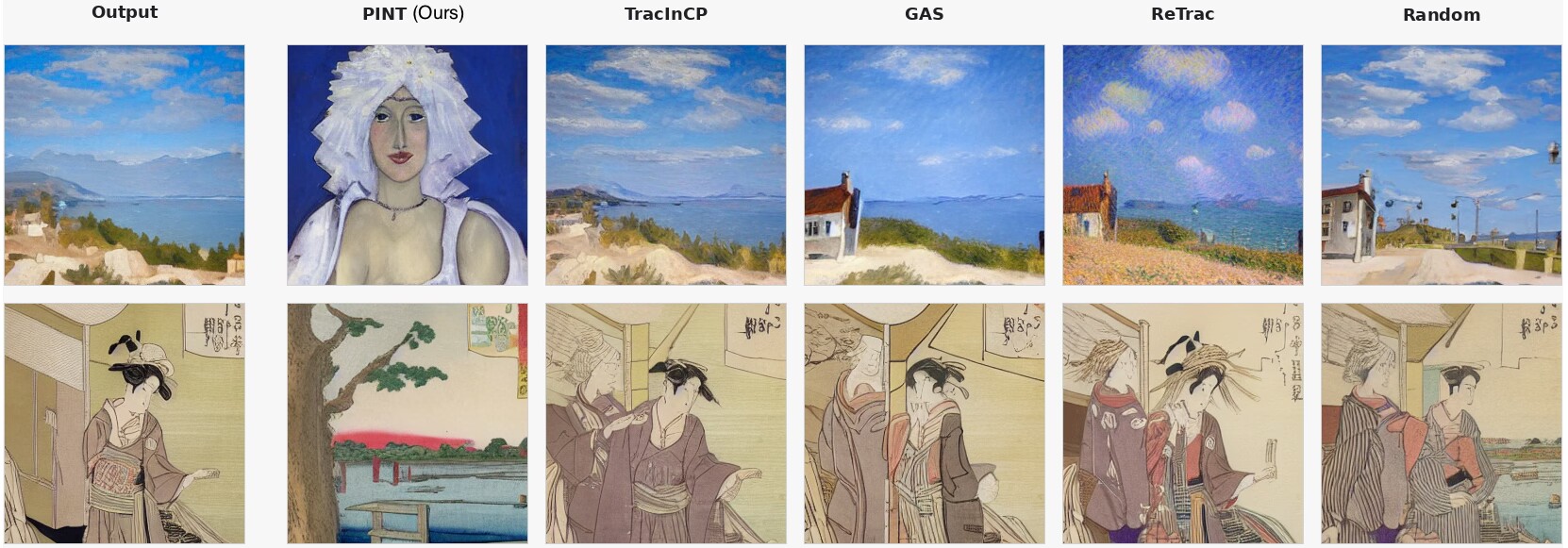}
        \caption{
        Selected counterfactual examples on ArtBench2.
        More examples are provided in
        Appendix~\ref{subsec:conterfactual_vis}.        \textbf{Removing PINT-attributed samples produces larger visual changes than removing samples selected by the baselines.}        }
        \label{fig:counterfactual_artbench2_stripped}
    \end{minipage}
\end{figure}

\input{sections/01_introduction}\input{sections/03_preliminaries}\input{sections/04_choice_of_the_model_output_function}

\input{sections/05_methodology_in_progress}\input{sections/06_experiments_ongoing} \input{sections/07_discussion_and_limitations}\input{sections/08_conclusion}\bibliographystyle{tmlr}
{\small
\bibliography{References}
}

\appendix

\input{appendices/08_justification_for_using_the_first_order_approximat}\input{appendices/09_experiments_details}\input{appendices/10_other_results}\input{appendices/11_motivating}\end{document}

%% file: macros.tex
\newcommand{\query}{q}
\newcommand{\queryspace}{\mathcal{Q}}

\newcommand{\statespace}{\mathcal{X}}

\newcommand{\noisepred}{\hat{\noisevar}_{\modelparam}}

\newcommand{\adamupdate}[3]{%
  \mathbf{u}^{\mathrm{AdamW},(#3)}_{#1,#2}%
}

\providecommand{\trainpoint}[1]{z^{(#1)}}
\providecommand{\trainparams}[1]{\modelparam_{#1}}
\providecommand{\learningrate}[1]{\stepeta_{#1}}

\providecommand{\gradtheta}{\nabla_{\theta}}

\providecommand{\img}{y}

\newcommand{\reversenoise}{\boldsymbol{\xi}}

\providecommand{\normaldist}{\mathcal{N}}
\providecommand{\expectation}{\mathbb{E}}
\providecommand{\cumalphacoeff}{\bar{\alpha}}
\providecommand{\alphacoeff}{\alpha}
\providecommand{\noisevar}{\epsilon}
\providecommand{\modelparam}{\theta}
\providecommand{\stepeta}{\eta}
\providecommand{\attrsymbol}{\tau}
\providecommand{\lossymbol}{\ell}
\providecommand{\contribsymbol}{\phi}
\providecommand{\differenceop}{\Delta}
\providecommand{\correlationcoeff}{\rho}
\providecommand{\dataset}{\mathcal{D}}
\providecommand{\datasetsize}{N}
\providecommand{\nsteps}{\mathcal{K}}
\providecommand{\ncheckpoints}{T}
\providecommand{\statevar}{x}
\providecommand{\outputfun}{f}

%% file: sections/01_introduction.tex
\section{Introduction}

Denoising diffusion models, which generate images, audio, and other data by reversing a progressive noise-corruption process \citep{sohldickstein2015deepunsupervisedlearningusing,NEURIPS2020_4c5bcfec,song2021scorebasedgenerativemodelingstochastic,nichol2021improved}, are increasingly used in creative and commercial applications.
This has raised concerns about copyright, licensing, and the potential replication of creators' works in training data \citep{Franceschelli_2022,somepalli2022diffusionartdigitalforgery}.
These concerns motivate the problem of \emph{data attribution}, in which we seek to identify how individual training samples influence a particular generated output \citep{Hammoudeh_2024}.
Beyond copyright and compensation, reliable attribution is relevant to model interpretability and dataset debugging \citep{koh2020understandingblackboxpredictionsinfluence,pruthi2020estimatingtrainingdatainfluence}, machine unlearning \citep{georgiev2024attributetodeletemachineunlearningdatamodel}, and the detection and mitigation of harmful or poisoned training examples \citep{koh2020understandingblackboxpredictionsinfluence,Hammoudeh_2024}, and can further guide the maintenance and refinement of training datasets \citep{Hammoudeh_2024}.

In the literature, a training sample's contribution can be characterized by how the model's output changes when that sample is removed or reweighted and the model is retrained \citep{koh2020understandingblackboxpredictionsinfluence,Hammoudeh_2024}. 
Since directly computing this quantity requires expensive counterfactual retraining, recent diffusion attribution methods approximate changes in counterfactual model performance via Taylor approximations to scalar-valued surrogate metrics
\citep{dai2023trainingdataattributiondiffusion,xie2024dataattributiondiffusionmodels,zheng2024intriguingpropertiesdataattribution}.
A notable recent development is Diffusion Attribution Score (DAS), which extends the attribution target from a scalar surrogate function to the vector-valued predicted noise field at noise-corrupted versions of a generated output, thereby directly measuring changes in noise predictions and improving attribution performance \citep{lin2025diffusionattributionscoreevaluating}.
However, its computation relies on information beyond the individual candidate samples being attributed.
Specifically, DAS, like the TRAK framework \citep{park2023trakattributingmodelbehavior} on which it builds and the related method D-TRAK \citep{zheng2024intriguingpropertiesdataattribution}, requires gradient Gram matrix inversions based on a reference set of training samples.
Another classical approach to data attribution, influence functions \citep{koh2020understandingblackboxpredictionsinfluence}, similarly requires extra information from other training samples for inverse-curvature computations.
In contrast, methods such as TracInCP \citep{pruthi2020estimatingtrainingdatainfluence} and the first-order formulation of In-Run Data Shapley \citep{wang2025datashapleytrainingrun} provide a practical framework for attributing training data contributions by accumulating local effects along the training process, allowing candidate training samples to be scored independently.

Motivated by the practical advantages of TracinCP and inspired by DAS's predicted-noise target, we introduce \textit{\textbf{P}redicted-noise \textbf{IN}fluence \textbf{T}racing} (PINT), a checkpoint-based diffusion attribution framework that extends existing loss-based TracInCP methods to attribute changes in the predicted noise field.
Instead of defining attribution solely through an endpoint loss, PINT estimates each training sample's contribution to the accumulated change in noise predictions around a fixed generated output across training checkpoints.
This formulation preserves the sample-wise separability of TracInCP: for a fixed query and training run, each training sample's attribution score can be computed independently, without requiring other training samples' gradients or attribution scores.
This places PINT alongside TracInCP and its variants GAS and Diffusion-ReTrac, which likewise score candidates independently and accumulate contributions from additional checkpoints (\cref{tab:attribution_methods}).

Our contributions are as follows:
\begin{itemize}
    \item We propose PINT, a TracIn-style attribution method that traces changes in a diffusion model's predicted noise across training checkpoints, scoring each training sample independently without reference data or matrix inversion. We also give an AdamW-aware variant that simulates the optimizer's updates from stored states, which generally improves the other TracIn-style baselines as well.
    \item We show that PINT outperforms the checkpoint-based attribution baselines across multiple benchmarks and counterfactual evaluations, spanning both pixel-space and latent diffusion models.
\end{itemize}

%% file: sections/03_preliminaries.tex
\section{Preliminaries}

\subsection{Diffusion Models}
\label{sec:diffusion-models}

We consider discrete-time conditional diffusion models trained with the standard Denoising Diffusion Probabilistic Model (DDPM) loss \citep{NEURIPS2020_4c5bcfec}.
The training dataset is
\begin{equation}
\dataset = \left\{ \trainpoint{i} \right\}_{i=1}^{\datasetsize},
\qquad
\trainpoint{i} := \left(\img^{(i)}, \query^{(i)}\right),
\end{equation}
where $\img^{(i)}$ denotes the $i$-th data sample (e.g., an image), and $\query^{(i)} \in \queryspace$ denotes its associated conditioning information, such as a class label, a set of semantic tags, or a textual description.

DDPMs define a forward diffusion process that gradually corrupts a clean image by adding Gaussian noise over $\nsteps$ diffusion steps.
Let $\{\alphacoeff_k\}_{k=1}^{\nsteps}$ be a predefined sequence of coefficients, where $0 < \alphacoeff_k < 1$, controlling the amount of signal retained at each diffusion step.
We define
$\cumalphacoeff_k := \prod_{s=1}^{k}\alphacoeff_s$, and for a training sample $\trainpoint{i}=(\img^{(i)},\query^{(i)})$, we define its $k$-step corrupted version as
\begin{equation}
\trainpoint{i}(\noisevar,k)
:=
\left(
\sqrt{\cumalphacoeff_k}\img^{(i)}
+
\sqrt{1-\cumalphacoeff_k}\,\noisevar,
\query^{(i)}
\right),
\qquad
\noisevar \sim \normaldist(0,I).
\end{equation}

For a conditioned state $(\img_k,\query)$ at diffusion step $k$, the model $\noisepred(\img_k,k,\query)$ predicts its noise component.
For notational convenience, we write $\noisepred(\img,k,\query)$ as $\noisepred(\statevar,k)$, where $\statevar=(\img,\query)\in\statespace$.
The model parameters $\modelparam^{*}$ are obtained as
\begin{equation}
\label{eq:overall-loss}
\modelparam^{*}
=
\arg\min_{\modelparam}
\frac{1}{\datasetsize}
\sum_{i=1}^{\datasetsize}
\lossymbol(\modelparam,\trainpoint{i}),
~\text{with}~
\lossymbol(\modelparam,\trainpoint{i})
=
\expectation_{k}
\Bigg[\underbrace{\expectation_{\noisevar} \left[
\left\|
\noisepred
\left(
\trainpoint{i}(\noisevar,k),k
\right)
-
\noisevar
\right\|_2^2\right]}_{\lossymbol_k(\modelparam,\trainpoint{i})}
\Bigg],
\end{equation}
with $k$ sampled uniformly from $\{1,\ldots,\nsteps\}$ and $\noisevar \sim \normaldist(0,I)$.

After training, the DDPM reverse process generates an image through a conditional Markov chain with transitions
\begin{equation}
p_{\modelparam}(\img_{k-1}\mid\img_k,\query)
=
\normaldist\left(
\frac{1}{\sqrt{\alphacoeff_k}}
\left[
\img_k
-
\frac{1-\alphacoeff_k}{\sqrt{1-\cumalphacoeff_k}}
\noisepred(\img_k,k,\query)
\right],
\sigma_k^2 I
\right),
\end{equation}
where $\sigma_k^2$ is the variance of the Gaussian noise added at reverse step $k$.
Each reverse step can therefore be written as
\begin{equation}
\img_{k-1}
=
\boldsymbol{\mu}_{\modelparam}(\img_k,k,\query)
+
\sigma_k\reversenoise_k,
\end{equation}
where $\reversenoise_k \sim \normaldist(0,I)$ is sampled independently at each step.

Given an initial Gaussian noise sample $\img_\nsteps$ and a conditioning query $\query\in\queryspace$, repeatedly applying the reverse process under a reference model produces a sampled trajectory
\begin{equation}
(\img_\nsteps,\query)
\rightarrow
(\img_{\nsteps-1}^{\mathrm{ref}},\query)
\rightarrow
\cdots
\underbrace{(\img_{k}^{\mathrm{ref}},\query)}_{\statevar_k^{\mathrm{ref}} \in \statespace}
\rightarrow
\cdots
\rightarrow
(\img_0^{\mathrm{ref}},\query),
\end{equation}
where $\img_0^{\mathrm{ref}}$ is the final generated image and $\statevar_k^{\mathrm{ref}} := (\img_{k}^{\mathrm{ref}},\query) \in \statespace$.
Our formulation does not require a particular sampler; reference trajectories can also be generated using DDIM sampling \citep{song2021denoising}.

\subsection{Checkpoint-based Data Attribution} 
\label{sec:data-attribution}
Given a diffusion model $\epsilon_{\modelparam_\mathrm{ref}}$ with reference parameters $\modelparam_{\mathrm{ref}} \in \mathbb{R}^p$ trained on dataset $\dataset$, we consider a \emph{target function}
$\outputfun:\mathbb{R}^{p}\rightarrow\mathbb{R}^{d}$.
In the literature, $\outputfun$ is often chosen to encode the diffusion
loss $\lossymbol$ or related scalar surrogate objectives
\citep{park2023trakattributingmodelbehavior,
zheng2024intriguingpropertiesdataattribution,
georgiev2023journeydestinationdataguides,
xie2024dataattributiondiffusionmodels}.
Data attribution aims to quantify the contribution of each training
sample $\trainpoint{i}\in\dataset$ to the output
$\outputfun(\modelparam_{\mathrm{ref}})$.

Such a contribution is commonly interpreted through the counterfactual
effect of removing $\trainpoint{i}$ and retraining the model to obtain parameters $\modelparam_{\setminus i}$.
The corresponding counterfactual change is
\begin{equation}
\outputfun(\modelparam_{\mathrm{ref}})
-
\outputfun(\modelparam_{\setminus i}).
\end{equation}

Computing such leave-one-out effects for all $\datasetsize$ training samples would require $\datasetsize$ additional model retrainings, which is prohibitively expensive for large-scale models.
TracInCP \citep{pruthi2020estimatingtrainingdatainfluence} instead accumulates local contributions along the training process using first-order gradients evaluated at saved checkpoints. This structure allows candidate training points to be scored independently, without accessing other training points or constructing dataset-level reference matrices or curvature approximations required by other approaches (cf. \cref{tab:attribution_methods}).
It also allows contributions from subsequent training on new data to be accumulated using the additional checkpoints.

Let $\{\trainparams{t}\}_{t=1}^{\ncheckpoints}$ denote $\ncheckpoints$ model checkpoints saved during training. 
Given a training sample $\trainpoint{i}\in\dataset$ and a chosen target function $\outputfun$, consider a hypothetical gradient update (at learning rate $\learningrate{t}$) to the model parameters evaluated at checkpoint
$\trainparams{t}$ using $\trainpoint{i}$:
\begin{equation}
\trainparams{t}^{(i,+)}
=
\trainparams{t}
-
\learningrate{t}
\gradtheta\lossymbol(\trainparams{t},\trainpoint{i}).
\end{equation}
Let $J_{\outputfun}(\modelparam)\in\mathbb{R}^{d\times p}$ denote the Jacobian of $\outputfun$ with respect to $\modelparam$. The change in $\outputfun$ induced by this update can be approximated using a first-order Taylor expansion, yielding the TracInCP data attribution score $\attrsymbol_{\mathrm{TracIn}}^{(t)}$:
\begin{equation}\label{eq:tracin_vector}
\outputfun\!\left(\trainparams{t}^{(i,+)}\right)
-
\outputfun(\trainparams{t})
\approx
J_{\outputfun}(\trainparams{t})
\left(
\trainparams{t}^{(i,+)}-\trainparams{t}
\right)
\approx
-\underbrace{\learningrate{t}
J_{\outputfun}(\trainparams{t})
\gradtheta\lossymbol(\trainparams{t},\trainpoint{i})}_{\attrsymbol_{\mathrm{TracIn}}^{(t)}
\left(\trainpoint{i},\outputfun\right)}.
\end{equation}
For additional details regarding this construction and its connection to the Shapley value \citep{wang2025datashapleytrainingrun}, please refer to Appendix~\ref{app}.
Aggregating over the saved checkpoints gives
\begin{equation}
\attrsymbol_{\mathrm{TracIn}}
\left(\trainpoint{i},\outputfun\right)
=
\sum_{t=1}^{\ncheckpoints-1}
\attrsymbol_{\mathrm{TracIn}}^{(t)}
\left(\trainpoint{i},\outputfun\right).
\end{equation}
For scalar-valued $\outputfun$, this expression reduces to the gradient inner product used by TracInCP. For vector-valued $\outputfun$, it yields a vector of contributions, one for each
target component.

%% file: sections/04_choice_of_the_model_output_function.tex
\subsection{Predicted-Noise as the Data Attribution Target}
\label{sec:choice-output-function}

Regardless of the attribution algorithm, the choice of target function $\outputfun$ is essential, as it determines which aspect
of a particular generated output the attribution score measures.
Following \cref{sec:data-attribution}, $\outputfun$ is a function of the model parameters, with the generated endpoint $\statevar_0^{\mathrm{ref}}$ to be attributed held fixed.

A common scalar target function is the diffusion loss,
$\outputfun(\modelparam)
=\lossymbol(\modelparam,\statevar_0^{\mathrm{ref}})$,
used in TracIn implementations \citep{pruthi2020estimatingtrainingdatainfluence} and studied among the target functions evaluated by D-TRAK \citep{zheng2024intriguingpropertiesdataattribution}.
For this loss-based target,
the counterfactual difference is given by
\begin{equation}
\attrsymbol_{\mathrm{D\text{-}TRAK}}
\left(\trainpoint{i},\statevar_0^{\mathrm{ref}}\right)
:=
\expectation_{\noisevar,k}
\left[
\left\|
\hat{\noisevar}_{\modelparam_{\mathrm{ref}}}
\left(\statevar_0^{\mathrm{ref}}(\noisevar,k),k\right)
-
\noisevar
\right\|_2^2
\right]
-
\expectation_{\noisevar,k}
\left[
\left\|
\hat{\noisevar}_{\modelparam_{\setminus i}}
\left(\statevar_0^{\mathrm{ref}}(\noisevar,k),k\right)
-
\noisevar
\right\|_2^2
\right].
\end{equation}

In contrast, the Diffusion Attribution Score (DAS)
\citep{lin2025diffusionattributionscoreevaluating}
aims to directly compare the reference and retrained models' predictive distributions through their Kullback--Leibler (KL) divergence.
This comparison is approximated by the expected squared difference between their vector-valued noise predictions at noisy versions of the fixed reference endpoint:
\begin{equation}
\attrsymbol_{\mathrm{DAS}}
\left(\trainpoint{i},\statevar_0^{\mathrm{ref}}\right)
:=
\expectation_{\noisevar,k}
\left[
\left\|
\hat{\noisevar}_{\modelparam_{\mathrm{ref}}}
\left(\statevar_0^{\mathrm{ref}}(\noisevar,k),k\right)
-
\hat{\noisevar}_{\modelparam_{\setminus i}}
\left(\statevar_0^{\mathrm{ref}}(\noisevar,k),k\right)
\right\|_2^2
\right].
\end{equation}
Both models are evaluated on the same corrupted reference endpoint
with the same noise $\noisevar$ and timestep $k$.

Let $\mathbf{J}_{\mathrm{ref},k}(\noisevar)$ denote the Jacobian of the noise prediction with respect to the parameters,
evaluated at $\modelparam_{\mathrm{ref}}$:
\begin{equation}
\mathbf{J}_{\mathrm{ref},k}(\noisevar)
:=
\left.
\frac{\partial
\hat{\noisevar}_{\modelparam}
\left(\statevar_0^{\mathrm{ref}}(\noisevar,k),k\right)}
{\partial \modelparam}
\right|_{\modelparam=\modelparam_{\mathrm{ref}}}.
\end{equation}
A first-order expansion around $\modelparam_{\mathrm{ref}}$ gives
\begin{equation}
\label{eq:DAStarget}
\attrsymbol_{\mathrm{DAS}}
\left(\trainpoint{i},\statevar_0^{\mathrm{ref}}\right)
\approx
\expectation_{\noisevar,k}
\left[
\left\|
\mathbf{J}_{\mathrm{ref},k}(\noisevar)
\left(\modelparam_{\mathrm{ref}}
-\modelparam_{\setminus i}\right)
\right\|_2^2
\right].
\end{equation}
This predicted-noise target motivates PINT, which estimates
noise-prediction changes by accumulating first-order contributions
across training checkpoints.

%% file: sections/05_methodology_in_progress.tex
\section{PINT: \underline{P}redicted-noise \underline{IN}fluence \underline{T}racing}
DAS \citep{lin2025diffusionattributionscoreevaluating} estimates $\modelparam_{\mathrm{ref}}-\modelparam_{\setminus i}$
using a Newton approximation involving a Gram matrix computed from a set of reference training data samples.
While there are several established ways of choosing this reference set, all generally require it to include points besides the specific candidates one may wish to attribute.
In contrast, TracInCP \citep{pruthi2020estimatingtrainingdatainfluence} can score each candidate training sample independently. To retain this flexibility while measuring changes in noise predictions, we combine the predicted-noise target of DAS with the TracInCP framework in \cref{eq:tracin_vector}.

The main conceptual challenge is that this target is vector-valued, unlike the scalar
loss-based target commonly used in TracInCP.
Motivated by \cref{eq:DAStarget}, we choose the target function
\begin{equation}
\outputfun_k(\modelparam)
=
\expectation_{\noisevar}
\left[
\hat{\noisevar}_{\modelparam}
\left(
\statevar_0^{\mathrm{ref}}(\noisevar,k),k
\right)
\right].
\end{equation}
For each saved checkpoint
$\trainparams{t}\in\{\trainparams{t}\}_{t=1}^{\ncheckpoints}$,
we evaluate its parameter Jacobian
\begin{equation}
J_{t,k}
=
\frac{\partial\outputfun_k}{\partial\modelparam}
(\trainparams{t}),
\end{equation}
and for a training sample $\trainpoint{i}\in\dataset$, the
noise-prediction loss at the same diffusion timestep $k$ is
$\lossymbol_k(\trainparams{t},\trainpoint{i})$,
defined in \cref{eq:overall-loss}.

Under the TracInCP formulation in \cref{eq:tracin_vector},
$
-\learningrate{t}
J_{t,k}
\gradtheta\lossymbol_k(\trainparams{t},\trainpoint{i})
$ 
approximates the first-order change in the expected noise prediction
due to training on $\trainpoint{i}$ at checkpoint $\trainparams{t}$.
Since these changes have directions, reducing each checkpoint's
contribution to a scalar magnitude would lose information about
how the contributions combine.
We therefore accumulate the vector-valued contributions
across checkpoints at each diffusion timestep:
\begin{equation}\
\label{eq:pint_k}
\attrsymbol_{\mathrm{PINT}}^k
=
-\sum_{t=1}^{\ncheckpoints-1}
\learningrate{t}
J_{t,k}
\gradtheta\lossymbol_k(\trainparams{t},\trainpoint{i}).
\end{equation}
To measure the magnitude of the accumulated changes,
we use the squared-distance comparison in \cref{eq:DAStarget}
and average over diffusion timesteps:
\begin{equation}
\label{equ:PINT}
\attrsymbol_{\mathrm{PINT}}
\left(
\statevar_0^{\mathrm{ref}},\trainpoint{i}
\right)
=
\expectation_{k}
\left[
\left\|
\attrsymbol_{\mathrm{PINT}}^k
\right\|_2^2
\right].
\end{equation}

This construction is summarized in \cref{alg:pint}. %

\begin{algorithm}[t]
\DontPrintSemicolon
\caption{\textbf{PINT}: \textbf{P}redicted-noise \textbf{IN}fluence \textbf{T}racing}
\label{alg:pint}
\KwIn{
$\trainpoint{i}$,
$\statevar_0^{\mathrm{ref}}$,
$\{\trainparams{t}\}_{t=1}^{\ncheckpoints}$,
$\{\learningrate{t}\}_{t=1}^{\ncheckpoints}$,
$\nsteps$
}
\KwOut{
$\attrsymbol_{\mathrm{PINT}}
(\statevar_0^{\mathrm{ref}},\trainpoint{i})$
}

$\attrsymbol_{\mathrm{PINT}}\leftarrow 0$\;

\For{$k=1,\ldots,\nsteps$}{
    $\attrsymbol_{\mathrm{PINT}}^k\leftarrow\mathbf{0}$\;

    \For{$t=1,\ldots,\ncheckpoints-1$}{
        $\noisevar,\noisevar^{(i)}
        \overset{\mathrm{i.i.d.}}{\sim}\mathcal{N}(0,I)$
        \Comment*[r]{Sample query and training noise}

        $J_{t,k}\leftarrow
        \left.
        \dfrac{\partial
        \hat{\noisevar}_{\modelparam}
        \left(\statevar_0^{\mathrm{ref}}(\noisevar,k),k\right)}
        {\partial\modelparam}
        \right|_{\modelparam=\trainparams{t}}$
        \Comment*[r]{Estimate the query Jacobian}

        $\mathbf{g}_{t,k}\leftarrow
        \left.
        \nabla_{\modelparam}
        \left\|
        \hat{\noisevar}_{\modelparam}
        \left(\trainpoint{i}(\noisevar^{(i)},k),k\right)
        -\noisevar^{(i)}
        \right\|_2^2
        \right|_{\modelparam=\trainparams{t}}$
        \Comment*[r]{Estimate the training loss gradient}

        $\attrsymbol_{\mathrm{PINT}}^k
        \leftarrow
        \attrsymbol_{\mathrm{PINT}}^k
        -
        \learningrate{t}J_{t,k}\mathbf{g}_{t,k}$
        \Comment*[r]{Accumulate across checkpoints}
    }
    $\attrsymbol_{\mathrm{PINT}}
    \leftarrow
    \attrsymbol_{\mathrm{PINT}}
    +
    \frac{1}{\nsteps}
    \left\|\attrsymbol_{\mathrm{PINT}}^k\right\|_2^2$
    \Comment*[r]{Average squared norms across timesteps}
}

\Return{$\attrsymbol_{\mathrm{PINT}}$}
\end{algorithm}

\subsection{Generalizing beyond the use of SGD during training}
\label{subsec:admaw}
The raw loss gradient
$\gradtheta\lossymbol_k(\trainparams{t},\trainpoint{i})$
does not always represent the parameter update used during training.
For example, many state-of-the-art image diffusion models are trained with AdamW \citep{loshchilov2019decoupledweightdecayregularization}, which transforms the gradient using first-moment estimates $m_t$
and second-moment estimates $v_t$ at checkpoint $\trainparams{t}$, and applies decoupled weight decay.

To account for this, we also consider an optimizer-aware variant of PINT,
following the strategy used by \citet{xia2024lessselectinginfluentialdata} for instruction tuning of language models.
\citet{xia2024lessselectinginfluentialdata} extend TracIn by replacing training-sample gradients with Adam \citep{kingma2017adammethodstochasticoptimization} updates computed from optimizer states saved during a warmup run.
We follow a similar strategy for diffusion models, additionally including AdamW's decoupled weight decay.

We store the AdamW optimizer state at each saved checkpoint. For a training sample $\trainpoint{i}$ at diffusion timestep $k$, we compute
\begin{equation}
g_{t,k}^{(i)}
=
\gradtheta
\lossymbol_k(\trainparams{t},\trainpoint{i}).
\end{equation}
Using the stored moments $m_t$ and $v_t$, we simulate one AdamW update with
this gradient: 
\begin{subequations}
\begin{align}
m_{t,k}^{(i)}
&=
\beta_1 m_t+(1-\beta_1)g_{t,k}^{(i)},\\
\label{eq:adamw-v}
v_{t,k}^{(i)}
&=
\beta_2 v_t+(1-\beta_2)\bigl(g_{t,k}^{(i)}\bigr)^2.
\end{align}
\end{subequations}
Here, $\beta_1,\beta_2\in[0,1)$ are the exponential decay rates for the first- and second-moment estimates.
After bias correction using the optimizer step count stored at the checkpoint, the simulated update is
\begin{equation}
\label{equ:adamw_update}
\adamupdate{t}{k}{i}
=
-\learningrate{t}
\left(
\frac{\widehat m_{t,k}^{(i)}}
{\sqrt{\widehat v_{t,k}^{(i)}}+\varepsilon_{\mathrm{opt}}}
+
\lambda\trainparams{t}
\right),
\end{equation}
where all operations are elementwise,
$\varepsilon_{\mathrm{opt}}>0$ is a small constant used to preserve numerical stability,
and $\lambda>0$ is the weight-decay coefficient.

In the vector attribution target function defined in \cref{eq:tracin_vector}, we replace the gradient-descent update $-\learningrate{t}\gradtheta
\lossymbol_k(\trainparams{t},\trainpoint{i})$
with the simulated AdamW update $\adamupdate{t}{k}{i}$, giving the AdamW-aware contribution:
\begin{equation}
\label{equ:adamw_pint}
\attrsymbol_{\mathrm{PINT\text{-}AdamW}}^k
=
\sum_{t=1}^{\ncheckpoints-1}
J_{t,k}\adamupdate{t}{k}{i}.
\end{equation}
We then compute the AdamW-aware attribution score by substituting these contributions into \cref{equ:PINT}. 

This substitution also applies to other TracIn-style attribution methods by replacing their gradient-descent updates with simulated AdamW updates, as detailed in Appendix~\ref{app:baselines}.

Notably, using a simulated single-sample update in \cref{equ:adamw_update} to estimate a sample's contribution is an approximation, since AdamW updates generally cannot be decomposed into a linear sum of individual samples' updates due to the squared term in \cref{eq:adamw-v}, preventing direct application of the SGD-based TracIn formulation (Appendix~\ref{app:tracin}).
Nevertheless, we find that the style of approximation above generally improves attribution performance for both PINT and the evaluated baselines, as shown in Appendix~\ref{app:adamw-analysis}.

\subsection{Scaling to large models}

To reduce the online computation cost of future attribution computations, we can precompute and store the query Jacobians $J_{t,k}$ and training gradients $\nabla_\modelparam \lossymbol_k(\modelparam_t, \trainpoint{i})$ for every checkpoint $t$, diffusion timestep $k$, and training point $\trainpoint{i}$.
However, storing them in the full parameter space can be expensive for large diffusion models.
We therefore use random projection~\citep{johnson1984extensions}
to reduce their storage cost, giving the following approximation to the contribution in \cref{eq:pint_k}:
\begin{equation}
\label{eq:jac-grad-prod}
\attrsymbol_{\mathrm{PINT}}^k
\approx
-\sum_{t=1}^{\ncheckpoints-1}
\learningrate{t}
J_{t,k}P
\left(
P^\top
\gradtheta\lossymbol_k(\trainparams{t},\trainpoint{i})
\right),
\end{equation}
where $P\in\mathbb{R}^{p\times r}$ has independent entries
$P_{ij}\sim\mathcal{N}(0,1/r)$ and projects the parameter
dimension from $p$ to $r\ll p$.
The following proposition bounds the approximation error for each entry of the Jacobian--gradient product. The proof is in \cref{sec:proof_random_projection}.

\begin{proposition}
\label{prop:random_projection}
Let $a,b\in\mathbb{R}^p$ be fixed vectors, and let
$\delta,\rho\in(0,1)$.
For $P\in\mathbb{R}^{p\times r}$ with independent entries
$P_{ij}\sim\mathcal{N}(0,1/r)$, there is a universal constant
$C>0$ such that, if
$r\ge C\delta^{-2}\log(4/\rho)$, then with probability
at least $1-\rho$,
\begin{equation}
\left|
(P^\top a)^\top(P^\top b)-a^\top b
\right|
\le
\frac{\delta}{2}
\left(\|a\|_2^2+\|b\|_2^2\right).
\end{equation}
\end{proposition}

To see what \Cref{prop:random_projection} gives for \cref{eq:jac-grad-prod}, let $a^\top$ be a row of $J_{t,k}$ and
$b=\gradtheta\lossymbol_k(\trainparams{t},\trainpoint{i})$.
The corresponding entry of the projected product is $(P^\top a)^\top(P^\top b)$, and the exact entry is $a^\top b$.
\cref{prop:random_projection} bounds the difference between the two, so we can store the $r$-dimensional
projected features $J_{t,k}P$ and $P^\top b$ instead of full $p$-dimensional ones, at a controlled cost in accuracy.

%% file: sections/06_experiments_ongoing.tex
\section{Experiments}

\begin{table*}[t]
\centering
\begin{threeparttable}
\caption{Operational requirements for attributing a small number of candidate training points. Data access requirements include preprocessing. Candidate gradients can be computed on demand for TracIn-based methods.
Continued-training attribution requires retaining additional checkpoints and, for Diffusion-ReTrac, the corresponding random seeds. \textbf{The bottom three rows, including our PINT, share the similar pointwise scoring structure and support accumulating contributions from additional checkpoints.}}
\label{tab:attribution_methods}

\footnotesize
\setlength{\tabcolsep}{6pt}
\renewcommand{\arraystretch}{1.18}

\begin{tabularx}{\textwidth}{
    @{}
    >{\raggedright\arraybackslash}p{0.17\textwidth}
    >{\raggedright\arraybackslash}X
    >{\raggedright\arraybackslash}X
    >{\raggedright\arraybackslash}X
    @{}
}
\toprule
Method &
Training data access &
Required preprocessing &
Attribution after continued training on new data \\
\midrule

DAS / D-TRAK / TRAK /\newline Journey-TRAK\tnote{1} &
Representative data beyond candidates &
Gradient features and reference-set matrix &
Recompute reference-set matrix \\

\addlinespace[4pt]
Influence functions\tnote{2} &
Representative data beyond candidates &
Curvature approximation &
Re-estimate curvature \\

\addlinespace[4pt]
Unlearning-based methods\tnote{3} &
Retained or removal data, depending on method &
Unlearning optimization to construct counterfactual models &
Repeat unlearning at the updated model \\

\midrule

TracInCP\tnote{4}, GAS\tnote{5}&
Candidate points only &
Saved training checkpoints &
Only compute additional checkpoint contributions \\

\addlinespace[4pt]
Diffusion-ReTrac\tnote{6} &
Candidates and random seeds &
Saved checkpoints and random seeds &
Only compute additional checkpoint contributions \\

\addlinespace[4pt]
\textbf{PINT} (ours) &
Candidate points only &
Saved training checkpoints &
Only compute additional checkpoint contributions \\

\bottomrule
\end{tabularx}

\begin{tablenotes}[flushleft]
\scriptsize
\item[] \tnote{1}\citep{park2023trakattributingmodelbehavior,zheng2024intriguingpropertiesdataattribution,georgiev2023journeydestinationdataguides};
\tnote{2}\citep{koh2020understandingblackboxpredictionsinfluence};
\tnote{3}\citep{murata2026guda,serrà2026trainingdataattributiondiffusion};
\tnote{4}\citep{pruthi2020estimatingtrainingdatainfluence};
\tnote{5}\citep{Hammoudeh_2022};
\tnote{6}\citep{xie2024dataattributiondiffusionmodels}.
\end{tablenotes}

\end{threeparttable}
\end{table*}

We evaluate PINT on four datasets using LDS and top-$K$ removal
experiments to assess how well it captures counterfactual changes
in model behavior. We use TracInCP \citep{pruthi2020estimatingtrainingdatainfluence}, Gradient Aggregated Similarity (GAS) \citep{Hammoudeh_2022}, and Diffusion-ReTrac \citep{xie2024dataattributiondiffusionmodels} as our primary baselines because they share PINT's pointwise scoring structure, as summarized in \Cref{tab:attribution_methods}.
Candidate training samples can be scored independently without constructing dataset-level reference statistics, and contributions from continued training can be accumulated using additional checkpoints.
In contrast, TRAK, DAS, and D-TRAK
\citep{park2023trakattributingmodelbehavior,lin2025diffusionattributionscoreevaluating,zheng2024intriguingpropertiesdataattribution} require reference statistics computed over a representative set of training samples, which can impose substantial preprocessing costs for large training corpora even when only a few candidates are of interest.

\subsection{Datasets and Models}
We evaluate PINT on the following four datasets.
Model architectures and training hyperparameters are detailed in
Appendix~\ref{app:model_training}.

\paragraph{3$\times$3 Pixel Dataset.}
We first evaluate on a synthetic dataset of 50,000 $3\times3$ images labeled by object shape, object color, and background color.
We train a pixel-space diffusion model from scratch for 200 epochs and generate samples using 1,000-step DDIM sampling~\citep{song2021denoising}.
Attribution features are projected to 4,096 dimensions. This dataset is designed so that counterfactual models starting from the same initial noise can follow different denoising trajectories while producing nearly identical outputs with similar diffusion losses (see Appendix~\ref{app:motivating_example}). This setting highlights PINT's ability to capture changes in intermediate noise predictions that output-based targets may miss. 

\paragraph{Shapes3D.}
We also evaluate on the conceptually similar Shapes3D dataset~\citep{3dshapes18}, which contains six labels: floor hue, wall hue, object hue, scale, shape, and orientation, with 10, 10, 10, 8, 4, and 15 possible values, respectively.
We construct a balanced subset of 20,000 images and train a conditional pixel-space diffusion model~\citep{NEURIPS2020_4c5bcfec,dhariwal2021diffusionmodelsbeatgans} from scratch for 200 epochs. The model is conditioned on four of the six labels, and samples are generated using 1,000-step DDIM sampling~\citep{song2021denoising}. Attribution features are projected to 4,096 dimensions.

\paragraph{CelebA.}
Following related literature~\citep{NEURIPS2020_4c5bcfec,park2023trakattributingmodelbehavior,zheng2024intriguingpropertiesdataattribution}, we also evaluate PINT using 10,000 CelebA~\citep{liu2015deeplearningfaceattributes} training images and their 40 binary facial labels.
Images are center-cropped and resized to 64$\times$64, and a conditional pixel-space DDPM~\citep{NEURIPS2020_4c5bcfec,dhariwal2021diffusionmodelsbeatgans} is trained from scratch for 200 epochs. The model is conditioned on the 40 binary facial attributes of each image. We generate samples using 50-step DDIM sampling~\citep{song2021denoising}. Attribution features are projected to 4,096 dimensions.

\paragraph{ArtBench2.}
We also showcase PINT in latent space diffusion models using
the two-class ArtBench2~\citep{liao2022artbenchdatasetbenchmarkinggenerative}
setting consisting of post impressionism and ukiyo-e,
as in~\citet{zheng2024intriguingpropertiesdataattribution}. The target training set contains 5,000 images balanced across the two classes. We fine-tune \texttt{miniSD}, a version of Stable Diffusion~\citep{rombach2022highresolutionimagesynthesislatent}, at 256$\times$256 resolution using U-Net attention LoRA~\citep{hu2021loralowrankadaptationlarge} with rank 128.
Fine-tuning runs for 100 epochs and 25 checkpoints are saved during fine-tuning for attribution. We generate samples using 50-step DDIM sampling~\citep{song2021denoising} with classifier-free guidance~\citep{ho2022classifierfreediffusionguidance}. Attribution features are projected to 32,768 dimensions.

\subsection{Evaluation Protocol}

\subsubsection{Linear Datamodeling Score (LDS)}
\label{par:LDS}

We use the Linear Datamodeling Score (LDS)~\citep{ilyas2022datamodelspredictingpredictionstraining} to evaluate data attribution methods.
Given a reference generation trajectory
$\{\statevar_k^{\mathrm{ref}}\}_{k=0}^{\nsteps}$,
we sample $M$ subsets $\{S_m\}_{m=1}^{M}$ of the full training set $\dataset$ and retrain a model $\modelparam^{(m)}$ on each subset using the original training procedure.
LDS measures the Spearman rank correlation between the summed attribution scores and the values of a chosen scalar-valued LDS target function $g$ across these subsets:
\begin{equation}
\label{eq:lds}
\operatorname{LDS}
\left(
\attrsymbol,\{\statevar_k^{\mathrm{ref}}\}_{k=0}^{\nsteps};g
\right)
\quad =
\correlationcoeff\left(
\left\{
\sum_{\trainpoint{i}\in S_m}
\attrsymbol
\left(\statevar_0^{\mathrm{ref}},\trainpoint{i}\right)
\right\}_{m=1}^{M},
\left\{
g\left(
\modelparam^{(m)},
\{\statevar_k^{\mathrm{ref}}\}_{k=0}^{\nsteps}
\right)
\right\}_{m=1}^{M}
\right),
\end{equation}
where $\correlationcoeff$ denotes the Spearman rank correlation and $\tau$ indicates the attribution score for a method in question.

We use the loss $\lossymbol(\modelparam,\statevar_0^{\mathrm{ref}})$
as one choice of $g$, matching the attribution target used by
TracInCP \citep{pruthi2020estimatingtrainingdatainfluence}
and Diffusion-ReTrac \citep{xie2024dataattributiondiffusionmodels}. Since it is the model's training
objective, it provides a natural target for LDS evaluation and
has been used in prior work
\citep{lin2025diffusionattributionscoreevaluating,zheng2024intriguingpropertiesdataattribution}.

We additionally consider predicted-noise deviation to directly measure changes in the model's noise-prediction behavior.
To make this target query-specific, we evaluate it along the reference generation trajectory and define
\begin{equation}
\label{eq:lds_traj}
g_{\mathrm{traj}}
\left(
\modelparam^{(m)},
\{\statevar_k^{\mathrm{ref}}\}_{k=0}^{\nsteps}
\right)
=
\frac{1}{\nsteps}
\sum_{k=1}^{\nsteps}
\left\|
\hat{\noisevar}_{\modelparam^{(m)}}
\left(\statevar_k^{\mathrm{ref}},k\right)
-
\hat{\noisevar}_{\modelparam_{\mathrm{ref}}}
\left(\statevar_k^{\mathrm{ref}},k\right)
\right\|_2^2.
\end{equation}
Intuitively, smaller predicted-noise differences along the reference trajectory indicate smaller local changes in the denoising updates, which can lead to less deviation in the generated trajectory.

Implementation details for both choices of $g$ are provided
in Appendix~\ref{app:lds_targets}.

\subsubsection{Counterfactual top-K removal}

To complement LDS, which assumes that training samples' influences are additive, an assumption that may not always hold~\citep{hu2025influentialsubsetselectionchallenges},
we conduct counterfactual top-$K$ removal experiments.

For each query, we remove the $K$ training samples with the highest attribution scores, retrain on the remaining data,
and regenerate the query using the same initial noise and sampling settings.
We interpret a larger deviation from the original generation as indicating a greater collective influence of the removed subset on the query.

\subsection{Main Results}

For our experiments, we compare PINT with other checkpoint-based gradient attribution methods, including TracInCP~\citep{pruthi2020estimatingtrainingdatainfluence},
Diffusion-ReTrac~\citep{xie2024dataattributiondiffusionmodels}, and GAS~\citep{Hammoudeh_2022}, a gradient-normalized variant of TracInCP.
These methods share PINT's pointwise scoring structure, as summarized in \Cref{tab:attribution_methods}.
Detailed baseline descriptions and implementations are provided in Appendix~\ref{app:baselines}.

We evaluate both the original methods, denoted by \emph{Raw}, and their optimizer-aware variants, denoted by \emph{AdamW}. As discussed in \Cref{subsec:admaw}, since we train our models with AdamW, we use the PINT formulation in \Cref{equ:adamw_pint}, whereas Raw PINT follows \Cref{equ:PINT}.
We extend this optimizer-aware formulation to all three
baselines, with implementation details in Appendix~\ref{app:baselines}.

\subsubsection{LDS Evaluation}

We evaluate LDS over 100 queries on each dataset using 192 uniformly sampled random subsets for retraining.
For the Toy dataset, each retraining subset contains
12,500 of the 50,000 training samples (25\%), and we compute
attribution scores for the entire training set.
For Shapes3D and CelebA, the retraining subsets contain
2,500 of 20,000 samples (12.5\%) and 2,500 of 10,000 samples
(25\%), respectively.
To reduce attribution computation time on these larger
datasets, we restrict attribution to 5,000 candidate
training samples per dataset (chosen uniformly at random); the 2,500 samples chosen for counterfactual retraining must be a subset of these attribution candidates.

\begin{table}[t]
\centering
\caption{Mean LDS (\%) over 100 queries on each dataset. Asterisks${}^*$ denote the best score in each column, and \textbf{bold} denotes the best score across both $\{\textit{Raw}, \textit{AdamW}\}$ variants. \textbf{PINT achieves the highest mean LDS under both Raw and AdamW settings across all three datasets and both LDS targets.}}
\label{tab:lds_all_datasets}
\small
\begin{tabular}{llcc|cc}
\toprule
& & \multicolumn{2}{c|}{Loss}
& \multicolumn{2}{c}{Predicted-noise deviation} \\
\cmidrule(lr){3-4}\cmidrule(lr){5-6}
Dataset & Method & Raw & AdamW & Raw & AdamW \\
\midrule
\multirow{4}{*}{$3\times3$ Toy}
& TracInCP & 24.58 & 23.85 & 14.56 & 15.36 \\
& GAS      & 18.63 & 19.02 & 14.70 & 13.70 \\
& Dif-ReTrac   & 14.44 & 16.32 & 10.22 & 11.23 \\
& PINT (ours)    & $29.23^*$ & $\textbf{33.25}^*$
           & $25.60^*$ & $\textbf{29.51}^*$ \\
\midrule
\multirow{4}{*}{Shapes3D}
& TracInCP & -1.42 & 3.19 & 3.72 & 18.29 \\
& GAS      &  1.85 & 3.78 & 11.47 & 21.97 \\
& Dif-ReTrac   & -1.83 & 1.89 & 3.16 & 13.57 \\
& PINT (ours)     & $4.24^*$ & $\textbf{8.20}^*$
           & $15.97^*$ & $\textbf{27.22}^*$ \\
\midrule
\multirow{4}{*}{CelebA}
& TracInCP & 1.49 & 11.92 & 4.48 & 7.77 \\
& GAS      & 8.80 & 11.85 & 8.25 & 6.88 \\
& Dif-ReTrac   & -1.11 & 4.46 & 1.02 & 5.00 \\
& PINT (ours)    & $9.23^*$ & $\textbf{22.25}^*$
           & $11.85^*$ & $\textbf{19.10}^*$ \\
\bottomrule
\end{tabular}
\end{table}

\begin{table}[t]
\centering
\small
\caption{Mean counterfactual deviations over 60 queries per dataset.
Higher values indicate a greater influence of the removed subset.
The best result for each dataset and metric is shown in \textbf{bold}. \textbf{PINT produces the largest mean counterfactual deviations across
all five metrics on both datasets.}}
\label{tab:topk_mean}
\setlength{\tabcolsep}{4pt}
\begin{tabular}{llccccc}
\toprule
Dataset & Method & Endpoint MSE & Trajectory MSE
& CLIP distance & LPIPS & DINO distance \\
\midrule
\multirow{5}{*}{CelebA}
& Random
& 0.000664 & 0.000744 & 0.008918 & 0.006051 & 0.009327 \\
& TracInCP
& 0.002338 & 0.002472 & 0.013665 & 0.014091 & 0.021212 \\
& GAS
& 0.001608 & 0.001674 & 0.014344 & 0.012453 & 0.020693 \\
& Dif-ReTrac
& 0.001592 & 0.001731 & 0.009431 & 0.008576 & 0.013782 \\
& PINT (ours)
& \textbf{0.003913} & \textbf{0.004089}
& \textbf{0.022809} & \textbf{0.026382} & \textbf{0.042132} \\
\midrule
\multirow{5}{*}{ArtBench2}
& Random
& 0.027309 & 0.045734 & 0.164020 & 0.439845 & 0.387245 \\
& TracInCP
& 0.028604 & 0.050781 & 0.181409 & 0.476865 & 0.445972 \\
& GAS
& 0.032045 & 0.054492 & 0.183332 & 0.479547 & 0.434078 \\
& Dif-ReTrac
& 0.039261 & 0.067179 & 0.212990 & 0.535462 & 0.506448 \\
& PINT (ours)
& \textbf{0.055917} & \textbf{0.103144}
& \textbf{0.272973} & \textbf{0.631484} & \textbf{0.668295} \\
\bottomrule
\end{tabular}
\end{table}

\paragraph{Loss-based LDS.}
As shown in \Cref{tab:lds_all_datasets}, PINT achieves
the highest mean loss-based LDS on all three datasets
when comparing methods under the same optimizer setting.
AdamW PINT achieves the highest mean loss-based LDS among
all evaluated configurations on each dataset, obtaining
33.25\%, 8.20\%, and 22.25\% on the Toy Dataset, Shapes3D,
and CelebA, respectively.
The strongest baseline results across both Raw and AdamW
settings are 24.58\%, 3.78\%, and 11.92\% on the same datasets (respectively), corresponding
to improvements of 8.67, 4.42, and 10.33 percentage points.

We note that all methods obtain loss-based LDS below 10\%
on Shapes3D. This may be because the retraining subsets contain only 12.5\% of the training data, compared with 25\% for the other two datasets.
Even with this smaller subset fraction, PINT still
outperforms the baselines under both the Raw and AdamW settings.

\paragraph{Predicted noise deviation-based LDS.}
PINT also achieves consistently higher mean LDS for predicted noise deviation.
AdamW PINT obtains 29.51\%, 27.22\%, and 19.10\%
on the Toy Dataset, Shapes3D, and CelebA, respectively,
exceeding the strongest AdamW baseline by
14.15, 5.25, and 11.33 percentage points.
These results support PINT's ability to predict changes
in intermediate noise predictions.

Across both targets and all three datasets, AdamW PINT
achieves the highest mean LDS among all evaluated
configurations. Raw PINT also achieves the highest mean
LDS among methods using the Raw formulation.
We provide paired statistical tests in
Appendix~\ref{app:statistical_result}, with LDS $p$-values reported
in \Cref{tab:lds_pvalues_all_datasets}.
The one-sided paired $t$-tests show that AdamW PINT
reliably outperforms every evaluated baseline
configuration on both targets across all three datasets.

\begin{figure*}[t]
    \centering
    \includegraphics[width=0.95\textwidth]{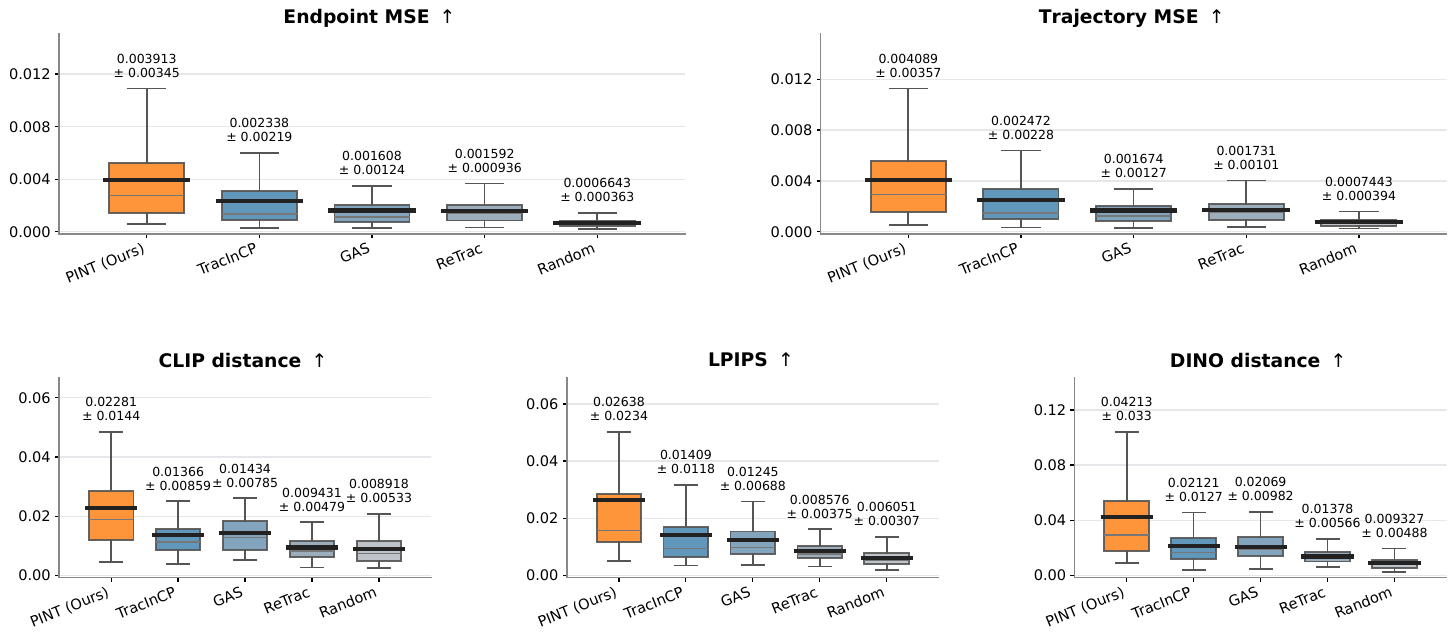}

    \medskip

    \includegraphics[width=0.95\textwidth]{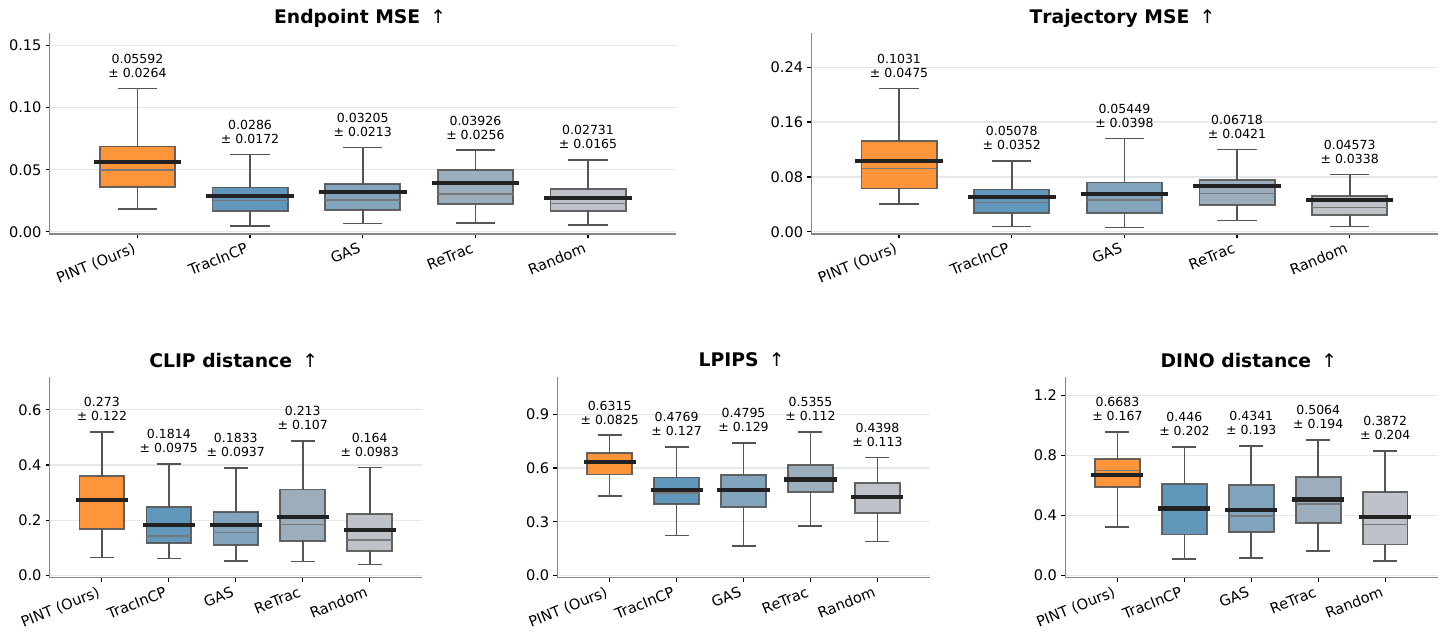}
    \caption{
    Counterfactual deviations after top-$K$ removal on
    \textbf{CelebA} (top) and \textbf{ArtBench2} (bottom)
    over 60 queries per dataset (higher is better).
    Boxes show the interquartile range; thin and thick lines
    mark medians and means, respectively.
    Whiskers follow the 1.5-IQR rule, with outliers hidden.
    Annotations show mean $\pm$ standard deviation over all queries.
    \textbf{PINT's distributions are shifted toward larger
    counterfactual deviations than those of the baselines
    across all five metrics on both datasets.}
    }
    \label{fig:celeba_artbench_topk}
\end{figure*}

\subsubsection{Counterfactual Top-$K$ Removal Evaluation}
\label{subsubsec:counterfactual_topk_removal_evaluation}

In this section, we evaluate counterfactual top-$K$ removal on CelebA
and on Stable Diffusion fine-tuned on ArtBench2 using LoRA.
For each query, we remove the 1,000 highest-scoring training
samples and retrain on the remaining data.
This corresponds to removing 1,000 of 10,000 samples
on CelebA and 1,000 of 5,000 samples on ArtBench2.
We regenerate each query using the same initial noise
and sampling settings, and additionally include random
removal as a baseline.

To reduce the cost of counterfactual retraining, we evaluate only the AdamW variants of PINT and the attribution baselines.
This choice is motivated by their consistently higher loss-based LDS on Shapes3D and CelebA.\footnote{Our additional analysis in Appendix~\ref{app:adamw-analysis} shows that the AdamW variants improve the CLIP, DINO, and LPIPS similarity between the top-$K$ selected training samples
and the generated endpoint for all methods and $K \in \{100, 500, 1000\}$ on both datasets
(pixel RMSE improves on CelebA but is mixed on ArtBench2).
Feature similarity has been explored as a signal for identifying training samples related to
a generated image~\citep{wang2023evaluatingdataattributiontexttoimage}.
We therefore interpret this improvement as additional supporting evidence of query relevance.}
As summarized in \Cref{tab:topk_mean}, PINT produces the largest mean counterfactual deviations across all five metrics on both datasets. The distributions across queries are shown in \Cref{fig:celeba_artbench_topk}.
Endpoint MSE measures the pixel-space mean squared error between the original and counterfactual generated endpoints, while trajectory MSE averages the pixel-space MSE over the 50 sampling timesteps.
CLIP distance~\citep{radford2021learningtransferablevisualmodels},
LPIPS~\citep{zhang2018unreasonableeffectivenessdeepfeatures},
and DINO distance~\citep{caron2021emergingpropertiesselfsupervisedvision}
additionally measure changes in learned image representations. We also provide counterfactual visualizations illustrating these changes in Appendix~\ref{subsec:conterfactual_vis}.
The paired statistical analysis in Appendix~\ref{app:statistical_result}, with $p$ values in \Cref{tab:topk_pvalues}, confirms that PINT significantly outperforms the baselines on all metrics for both datasets. 
These results indicate that PINT selects subsets with greater collective influence on the generated queries under our removal protocol.

%% file: sections/07_discussion_and_limitations.tex
\section{Limitations \& Future Work}
We discuss several limitations of our work and corresponding directions for future work.

\paragraph{Optimizer settings and theoretical justification.}
Our evaluation of optimizer-aware attribution is limited to models trained with AdamW.
Although the current PINT AdamW variant outperforms the evaluated TracIn baselines, the performance of the Raw variant under training settings with other optimizers remains unexplored.
Moreover, unlike SGD updates, AdamW updates generally cannot be decomposed into a linear sum of individual training samples' updates.
Our AdamW-aware formulation nevertheless uses simulated single-sample updates to estimate individual contributions and accumulates their effects additively, similar to the Adam-based influence formulation of \citet{xia2024lessselectinginfluentialdata} discussed in \cref{subsec:admaw}.
Although we analyze its empirical performance, the accuracy of this approximation is not theoretically characterized in this work.
Providing a theoretical justification for this approximation or improving the current variant is a natural direction for future work.

\paragraph{Extension to other domains.}
Beyond training settings, our experiments are limited to image generation, and extending our method to diffusion models in other domains may require further adaptation.
We trace each training sample's influence on predicted noise as a vector with both magnitude and direction, and reducing this vector to a scalar attribution score requires choosing which aspects of the change matter for the task.
For our image experiments, we focus on pixel differences, making the squared-distance comparison in \Cref{equ:PINT} a reasonable choice.
For other diffusion models, such as DiffWave for audio synthesis~\citep{kong2021diffwaveversatilediffusionmodel} and TimeGrad for time-series forecasting~\citep{rasul2021autoregressive}, one future direction is to investigate how to extract task-relevant information from this vector to form a scalar attribution score and evaluate its performance in these domains.

\paragraph{Interactions between training samples.}
Finally, our data attribution method focuses on estimating the influence of individual training samples. However, recent work highlights the limitations of leave-one-out attribution, showing that removing an individual training sample may have only a limited effect on the generated output as training datasets grow~\citep{dai2026outputs}. This motivates studying the collective influence of groups of training samples.
Such group influence generally cannot be estimated by simply summing individual leave-one-out influence scores, since training samples may interact with one another.
Extending our method to account for interactions between training samples and their joint influence is another direct direction for future work.

%% file: sections/08_conclusion.tex
\section{Conclusion}

We introduced \textit{\textbf{P}redicted-noise \textbf{IN}fluence \textbf{T}racing} (PINT), a checkpoint-based data attribution framework for diffusion models that estimates training
samples' influence on the predicted noise field.
PINT combines a vector-valued attribution target with the sample-wise separability of TracInCP, allowing candidate
training samples to be scored independently without dataset-level reference statistics or matrix inversions.
We also incorporated optimizer-aware updates to account for the AdamW training dynamics.
Across a synthetic toy dataset and public datasets, PINT achieves higher mean Linear Datamodeling Score (LDS) 
than the evaluated baselines under the same optimizer setting, with AdamW PINT performing best across all evaluated LDS settings.
Counterfactual top-$K$ removal experiments on CelebA and LoRA-fine-tuned Stable Diffusion on ArtBench2 further show that PINT identifies subsets whose removal produces more significant changes in the generated outputs than removing the same number of samples selected by the evaluated baselines. 

%% file: appendices/08_justification_for_using_the_first_order_approximat.tex
\newpage
\section{Proofs}
\label{sec:proofs}

\subsection{Justification for Using the First-Order Approximation as a Contribution Score}
\label{app}

\subsubsection{TracInCP}
\label{app:tracin}

TracInCP~\citep{pruthi2020estimatingtrainingdatainfluence} first considers an idealized training process in which the transition from $\trainparams{t}$ to $\modelparam_{t+1}$ is produced by a single training sample $\trainpoint{i}$. Under an SGD update, \begin{equation}
\modelparam_{t+1}
=
\trainparams{t}
-
\learningrate{t}
\gradtheta\lossymbol(\trainparams{t},\trainpoint{i}).
\end{equation}
For a chosen model target
function $\outputfun(\modelparam)$, a first-order Taylor expansion around $\trainparams{t}$ gives
\begin{equation}
\begin{aligned}
\outputfun(\modelparam_{t+1})-\outputfun(\trainparams{t})
&\approx
\gradtheta{}\outputfun(\trainparams{t})^{\top}
(\modelparam_{t+1}-\trainparams{t})
\\
&\approx
-\learningrate{t}
\gradtheta{}\outputfun(\trainparams{t})^{\top}
\gradtheta\lossymbol(\trainparams{t},\trainpoint{i}).
\end{aligned}
\end{equation}
Therefore, the effect of the update induced by $\trainpoint{i}$ on the chosen model output can be approximated by the corresponding gradient inner product. Summing this quantity over the training steps in which $\trainpoint{i}$ is used gives the original TracIn formulation.

This derivation can be extended directly to minibatch training. Let $B_t$ denote the minibatch used at training step $t$, with batch size $b$. Under SGD,
\begin{equation}
\modelparam_{t+1}
=
\trainparams{t}
-
\learningrate{t}
\gradtheta\lossymbol(\trainparams{t},B_t),
\end{equation}
where
\begin{equation}
\gradtheta\lossymbol(\trainparams{t},B_t)
=
\frac{1}{b}
\sum_{z^{(j)}\in B_t}
\gradtheta\lossymbol(\trainparams{t},z^{(j)}).
\end{equation}
Applying the same first-order approximation gives
\begin{equation}
\begin{aligned}
\outputfun(\modelparam_{t+1})-\outputfun(\trainparams{t})
&\approx
-\learningrate{t}
\gradtheta{}\outputfun(\trainparams{t})^{\top}
\gradtheta\lossymbol(\trainparams{t},B_t)
\\
&=
-\frac{\learningrate{t}}{b}
\sum_{z^{(j)}\in B_t}
\gradtheta{}\outputfun(\trainparams{t})^{\top}
\gradtheta\lossymbol(\trainparams{t},z^{(j)}).
\end{aligned}
\end{equation}
Since the minibatch gradient decomposes into the sum of the individual sample gradients, the contribution assigned to a sample $\trainpoint{i}\in B_t$ is
\begin{equation}
-\frac{\learningrate{t}}{b}
\gradtheta{}\outputfun(\trainparams{t})^{\top}
\gradtheta\lossymbol(\trainparams{t},\trainpoint{i}).
\end{equation}
This is the same expression as in \Cref{eq:tracin_vector}.
Since the batch size $b$ is fixed throughout training, the factor $1/b$ is constant across all checkpoints and training samples and can therefore be omitted without affecting the relative attribution scores.

\subsubsection{In-Run Data Shapley}
\label{app:inrun-shapley} 

A complementary interpretation follows from In-Run Data Shapley~\citep{wang2025datashapleytrainingrun}, which characterizes the contribution of a training sample through its marginal effect within a particular training run. 

At checkpoint $\trainparams{t}$, let $B_t \subseteq \dataset$ denote the set of training samples considered in a local update, and let $S \subseteq B_t$ be a subset of these samples. Define the hypothetical parameters obtained using only $S$ as
\begin{equation}
\trainparams{t}^{S}
=
\trainparams{t}
-
\learningrate{t}
\sum_{z^{(j)}\in S}
\gradtheta\lossymbol(\trainparams{t},z^{(j)}).
\end{equation}
For a chosen model output function $\outputfun(\modelparam)$, the marginal contribution of
$\trainpoint{i}\in B_t$ given $S\subseteq B_t\setminus\{\trainpoint{i}\}$ is
\begin{equation}
\differenceop_{t,i}(S;\outputfun)
=
\outputfun\!\left(\trainparams{t}^{S\cup\{\trainpoint{i}\}}\right)
-
\outputfun\!\left(\trainparams{t}^{S}\right).
\end{equation}
The corresponding Shapley value is
\begin{equation}
\contribsymbol_{t,i}(\outputfun)
=
\sum_{S\subseteq B_t\setminus\{\trainpoint{i}\}}
\frac{|S|!\left(|B_t|-|S|-1\right)!}{|B_t|!}
\,
\differenceop_{t,i}(S;\outputfun).
\end{equation}
Thus, $\contribsymbol_{t,i}(\outputfun)$ represents the contribution assigned to $\trainpoint{i}$, obtained as the weighted average of its marginal contribution over all subsets $S\subseteq B_t\setminus\{\trainpoint{i}\}$.

Similar to TracIn, In-Run Data Shapley applies a first-order Taylor approximation to obtain a tractable estimate of the local contribution. For any subset $S$,
\begin{equation}
\outputfun\!\left(\trainparams{t}^{S}\right)-\outputfun(\trainparams{t})
\approx
\gradtheta{}\outputfun(\trainparams{t})^{\top}
\left(
\trainparams{t}^{S}-\trainparams{t}
\right),
\end{equation}
which gives
\begin{equation}
\outputfun\!\left(\trainparams{t}^{S}\right)-\outputfun(\trainparams{t})
\approx
-\learningrate{t}
\sum_{z^{(j)}\in S}
\gradtheta{}\outputfun(\trainparams{t})^{\top}
\gradtheta\lossymbol(\trainparams{t},z^{(j)}).
\end{equation}
The first-order approximation is therefore additive over the samples in
$S$. Consequently, the marginal contribution of $\trainpoint{i}$ becomes independent of the particular subset $S$:
\begin{equation}
\differenceop_{t,i}(S;\outputfun)
\approx
-\learningrate{t}
\gradtheta{}\outputfun(\trainparams{t})^{\top}
\gradtheta\lossymbol(\trainparams{t},\trainpoint{i}).
\end{equation}
Since this quantity is the same for every subset $S$ in the Shapley average, the contribution assigned to $\trainpoint{i}$ by the first-order Shapley approximation has the closed form
\begin{equation}
\contribsymbol_{t,i}(\outputfun)
\approx
-\learningrate{t}
\gradtheta{}\outputfun(\trainparams{t})^{\top}
\gradtheta\lossymbol(\trainparams{t},\trainpoint{i}).
\end{equation}
Therefore, the same gradient inner product used by TracIn can also be interpreted as the first-order Shapley contribution assigned to $\trainpoint{i}$ within the local training update.

\subsection{Proof of Proposition~\ref{prop:random_projection}}
\label{sec:proof_random_projection}

\begin{proof}
By the Johnson--Lindenstrauss lemma and a union bound,
with probability at least $1-\rho$, we have
\begin{equation}
\left|
\|P^\top(a\pm b)\|_2^2-\|a\pm b\|_2^2
\right|
\leq
\delta\|a\pm b\|_2^2.
\end{equation}

By linearity of the projection and the polarization identity,
\begin{equation}
\begin{aligned}
(P^\top a)^\top(P^\top b)
&=
\frac{1}{4}
\left(
\|P^\top a+P^\top b\|_2^2
-
\|P^\top a-P^\top b\|_2^2
\right)\\
&=
\frac{1}{4}
\left(
\|P^\top(a+b)\|_2^2
-
\|P^\top(a-b)\|_2^2
\right).
\end{aligned}
\end{equation}
Similarly,
\begin{equation}
a^\top b
=
\frac{1}{4}
\left(\|a+b\|_2^2-\|a-b\|_2^2\right).
\end{equation}
Subtracting these identities and applying the triangle inequality
gives
\begin{equation}
\begin{aligned}
\left|
(P^\top a)^\top(P^\top b)-a^\top b
\right|
&=
\frac{1}{4}
\Bigl|
\left(\|P^\top(a+b)\|_2^2-\|a+b\|_2^2\right)
-
\left(\|P^\top(a-b)\|_2^2-\|a-b\|_2^2\right)
\Bigr|\\
&\leq
\frac{\delta}{4}
\left(\|a+b\|_2^2+\|a-b\|_2^2\right)
=
\frac{\delta}{2}
\left(\|a\|_2^2+\|b\|_2^2\right),
\end{aligned}
\end{equation}
where the last equality follows from the parallelogram identity. 
\end{proof}

%% file: appendices/09_experiments_details.tex
\section{Experiment Details}
\label{app:experiment_detail}

\subsection{Model Training Details}
\label{app:model_training}
Across all four datasets, we use AdamW with zero-initialized first- and second-moment estimates $m_t$ and $v_t$, with respective decay rates $\beta_1=0.9$ and $\beta_2=0.999$. The learning rate follows a cosine schedule after a $10\%$ linear warmup. For the 3$\times$3, Shapes3D, and CelebA experiments, we train pixel-space diffusion models using $\nsteps=1{,}000$ diffusion timesteps, with $\alphacoeff_k$ decreasing linearly from $0.9999$ to $0.98$, and an exponential moving average (EMA) of the model parameters is maintained with decay $0.999$.

\paragraph{3$\times$3 Pixel Dataset.}
The conditional convolutional denoiser has approximately $137\times10^3$ trainable parameters, 64 hidden channels, a 128-dimensional timestep embedding, and a 23-dimensional condition vector.
Training uses 50,000 examples for 200 epochs, a batch size of 256, a peak learning rate of $10^{-4}$, weight decay $10^{-4}$, and no dropout.

\paragraph{Shapes3D.}
The conditional U-Net~\citep{NEURIPS2020_4c5bcfec,dhariwal2021diffusionmodelsbeatgans} has approximately $33.52\times10^6$ trainable parameters, 160 base channels, channel multipliers $(1,2,2)$, two residual blocks per resolution, and a 128-dimensional timestep embedding.
A 34-dimensional condition vector concatenates one-hot encodings of shape, object hue, wall hue, and floor hue.
Training uses 20,000 Shapes3D examples~\citep{3dshapes18} for 200 epochs, a batch size of 16, a peak learning rate of $10^{-4}$, dropout $0.1$, and weight decay $10^{-4}$.

\paragraph{CelebA.}
The model shares the Shapes3D architecture but is conditioned on the 40 binary CelebA attributes~\citep{liu2015deeplearningfaceattributes}, giving approximately $33.53\times10^6$ trainable parameters.
Training uses 10,000 examples for 200 epochs, with the remaining hyperparameters matching those of Shapes3D.

\paragraph{ArtBench2.}
Following~\citet{zheng2024intriguingpropertiesdataattribution}, we fine-tune \texttt{miniSD}, a Stable Diffusion variant~\citep{rombach2022highresolutionimagesynthesislatent}, on 5,000 ArtBench2 images~\citep{liao2022artbenchdatasetbenchmarkinggenerative} at $256\times256$ resolution for 100 epochs.
Rank-128 LoRA modules~\citep{hu2021loralowrankadaptationlarge} on the U-Net attention layers introduce approximately $25.51\times10^6$ trainable parameters, while other parameters are frozen.
Training uses a peak learning rate of $3\times10^{-4}$ and weight
decay of $10^{-6}$. We use an attention dropout rate of $0.1$ and
drop the text conditioning with probability $0.1$ during training
to enable classifier-free guidance~\citep{ho2022classifierfreediffusionguidance}.
A per-device batch size of 8 with eight gradient accumulation steps gives an effective batch size of 64.

\subsection{LDS Target Implementation}
\label{app:lds_targets}
We compute the two targets $g$ in \Cref{eq:lds} as follows.
\paragraph{Loss.}
For the Toy dataset and Shapes3D, we average the diffusion loss over 100 uniformly spaced timesteps out of 1,000, using one Gaussian noise draw per timestep.
For CelebA, we use the 50 DDIM sampling timesteps, also with one noise draw each. \paragraph{Predicted-noise deviation.}
We compute \Cref{eq:lds_traj} along the fixed reference trajectory using all 1,000 timesteps for the Toy dataset and Shapes3D, and the 50 DDIM sampling timesteps for CelebA.

\subsection{Baselines}
\label{app:baselines}

All attribution methods use the same random projection $P$ introduced in Proposition~\ref{prop:random_projection} and the same checkpoints, saved every four epochs.
We use the model parameters stored at each checkpoint rather than their exponential moving averages (EMA).
They also share the same set of diffusion timesteps, denoted by $\nsteps$: 100 uniformly spaced timesteps for the Toy dataset and Shapes3D, and the 50 DDIM sampling timesteps for CelebA and ArtBench2.

For a training sample $\trainpoint{i}$ and query endpoint
$\statevar_0^{\mathrm{ref}}$, define
\begin{equation}
\begin{aligned}
g_{t,k}^{(i)}
=
\gradtheta\lossymbol_k
\left(\trainparams{t},\trainpoint{i}\right),
\quad
g_{t,k}^{\mathrm{ref}}
=
\gradtheta\lossymbol_k
\left(\trainparams{t},\statevar_0^{\mathrm{ref}}\right).
\end{aligned}
\end{equation}

\paragraph{TracInCP.}
TracInCP~\citep{pruthi2020estimatingtrainingdatainfluence}
accumulates gradient inner products across training checkpoints.
We first average the loss gradients over diffusion timesteps:
\begin{equation}
\bar g_t^{(i)}
=
\frac{1}{|\nsteps|}
\sum_{k\in\nsteps}g_{t,k}^{(i)},
\qquad
\bar g_t^{\mathrm{ref}}
=
\frac{1}{|\nsteps|}
\sum_{k\in\nsteps}g_{t,k}^{\mathrm{ref}}.
\end{equation}
The Raw attribution score is
\begin{equation}
\attrsymbol_{\mathrm{TracInCP\text{-}Raw}}
\left(\statevar_0^{\mathrm{ref}},\trainpoint{i}\right)
=
\sum_{t=1}^{\ncheckpoints-1}
\learningrate{t}
\left\langle
P^\top\bar g_t^{(i)},
P^\top\bar g_t^{\mathrm{ref}}
\right\rangle.
\end{equation}

For the AdamW variant, we apply the simulated update
from \Cref{subsec:admaw} to $\bar g_t^{(i)}$ and define
\begin{equation}
a_t^{(i)}
=
-\frac{\adamupdate{t}{\mathrm{avg}}{i}}{\learningrate{t}}.
\end{equation}
The resulting score is
\begin{equation}
\attrsymbol_{\mathrm{TracInCP\text{-}AdamW}}
\left(\statevar_0^{\mathrm{ref}},\trainpoint{i}\right)
=
\sum_{t=1}^{\ncheckpoints-1}
\learningrate{t}
\left\langle
P^\top a_t^{(i)},
P^\top\bar g_t^{\mathrm{ref}}
\right\rangle.
\end{equation}

\paragraph{GAS.}
Gradient Aggregated Similarity (GAS)~\citep{Hammoudeh_2022} is a normalized variant of TracInCP that focuses solely on the directionality of influence.
Using the timestep-averaged gradients defined above, we compute
\begin{equation}
\attrsymbol_{\mathrm{GAS\text{-}Raw}}
\left(\statevar_0^{\mathrm{ref}},\trainpoint{i}\right)
=
\sum_{t=1}^{\ncheckpoints-1}
\learningrate{t}
\frac{
\left\langle
P^\top\bar g_t^{(i)},
P^\top\bar g_t^{\mathrm{ref}}
\right\rangle
}{
\left\|P^\top\bar g_t^{(i)}\right\|_2
\left\|P^\top\bar g_t^{\mathrm{ref}}\right\|_2
}.
\end{equation}
For AdamW-GAS, we replace $\bar g_t^{(i)}$ with
$a_t^{(i)}$ in both the numerator and denominator.

\paragraph{Diffusion-ReTrac.}
Diffusion-ReTrac~\citep{xie2024dataattributiondiffusionmodels}
normalizes gradients at individual diffusion timesteps
before aggregation to reduce timestep-induced gradient-norm bias.

Since checkpoints are saved every four epochs, we recover four timestep--noise pairs per training sample for each checkpoint using the sampling random seeds saved during training.
Let $g_{t,r}^{(i)}$ denote the gradient at $\trainparams{t}$
using the $r$th pair, with learning rate $\eta_{t,r}$.
We compute
\begin{equation}
\attrsymbol_{\mathrm{ReTrac\text{-}Raw}}
\left(\statevar_0^{\mathrm{ref}},\trainpoint{i}\right)
=
\sum_{t=1}^{\ncheckpoints-1}
\sum_{r=1}^{4}
\eta_{t,r}
\left\langle
P^\top
\frac{g_{t,r}^{(i)}}{\|g_{t,r}^{(i)}\|_2},
\frac{1}{|\nsteps|}
\sum_{k\in\nsteps}
P^\top
\frac{g_{t,k}^{\mathrm{ref}}}
{\|g_{t,k}^{\mathrm{ref}}\|_2}
\right\rangle.
\end{equation}
For the AdamW variant, we define
\begin{equation}
a_{t,r}^{(i)}
=
-\frac{\adamupdate{t}{r}{i}}{\eta_{t,r}},
\end{equation}
using the simulated update from \Cref{subsec:admaw}.
We replace each normalized training gradient
$g_{t,r}^{(i)}/\|g_{t,r}^{(i)}\|_2$
with $a_{t,r}^{(i)}/\|a_{t,r}^{(i)}\|_2$.

\paragraph{Random.}
For the counterfactual top-$K$ removal experiments on
CelebA and ArtBench-2, we additionally include random removal.
For each query, we uniformly sample 1,000 training examples
without replacement and remove them before retraining.

%% file: appendices/10_other_results.tex
\section{Other Results}
\label{app:other_results}

\subsection{AdamW-aware Influence}
\label{app:adamw-analysis}
In this section, we analyze the effect of the AdamW-aware variants
on the performance of PINT and other baselines.

\paragraph{LDS.}
We focus on Shapes3D and CelebA to assess performance in more realistic settings with larger datasets and models, excluding the $3\times3$ Toy dataset because of its limited scale (\Cref{tab:lds_all_datasets}).

\begin{table*}[t]
\centering
\caption{
Mean LDS (\%) over 100 queries, comparing Raw and AdamW variants.
Green and red indicate increases and decreases, respectively.
Wins counts queries with higher LDS under AdamW out of 100 queries.
$p$-values are computed using one-sided paired $t$-tests with
99 degrees of freedom, testing null hypothesis $H_0:\mathbb{E}[\mathrm{LDS}_{\mathrm{AdamW}}
-\mathrm{LDS}_{\mathrm{Raw}}]\leq 0$. \textbf{AdamW-aware variants significantly improve mean LDS in 15 of the 16 evaluated dataset--method--target combinations ($p<0.01$).}
}
\label{tab:adamw_lds_paired}
\small
\setlength{\tabcolsep}{6pt}
\begin{tabular}{llccc|ccc}
\toprule
& & \multicolumn{3}{c|}{Loss}
& \multicolumn{3}{c}{Predicted-noise deviation} \\
\cmidrule(lr){3-5}\cmidrule(lr){6-8}
Dataset & Method
& Raw $\to$ AdamW & Wins & $p$
& Raw $\to$ AdamW & Wins & $p$ \\
\midrule
\multirow{4}{*}{Shapes3D}
& TracInCP
& \better{-1.42 \nearrow 3.19} & 73 & $1.45\times10^{-9}$
& \better{3.72 \nearrow 18.29} & 98 & $1.56\times10^{-33}$ \\
& GAS
& \better{1.85 \nearrow 3.78} & 66 & $2.75\times10^{-3}$
& \better{11.47 \nearrow 21.97} & 92 & $2.96\times10^{-23}$ \\
& Dif-ReTrac
& \better{-1.83 \nearrow 1.89} & 71 & $4.44\times10^{-8}$
& \better{3.16 \nearrow 13.57} & 90 & $1.50\times10^{-21}$ \\
& PINT
& \better{4.24 \nearrow 8.20} & 86 & $1.97\times10^{-18}$
& \better{15.97 \nearrow 27.22} & 100 & $6.22\times10^{-49}$ \\
\midrule
\multirow{4}{*}{CelebA}
& TracInCP
& \better{1.49 \nearrow 11.92} & 96 & $8.28\times10^{-32}$
& \better{4.48 \nearrow 7.77} & 72 & $5.81\times10^{-8}$ \\
& GAS
& \better{8.80 \nearrow 11.85} & 66 & $5.73\times10^{-6}$
& \worse{8.25 \searrow 6.88} & 43 & $0.955$ \\
& Dif-ReTrac
& \better{-1.11 \nearrow 4.46} & 94 & $3.75\times10^{-30}$
& \better{1.02 \nearrow 5.00} & 94 & $1.35\times10^{-26}$ \\
& PINT
& \better{9.23 \nearrow 22.25} & 98 & $1.20\times10^{-41}$
& \better{11.85 \nearrow 19.10} & 81 & $8.65\times10^{-14}$ \\
\bottomrule
\end{tabular}
\end{table*}

As shown in \Cref{tab:adamw_lds_paired}, the AdamW-aware variants significantly improve LDS in 15 of the 16 evaluated
dataset--method--target combinations (one-sided paired $t$-tests, all statistically significant with $p<0.01$).
On Shapes3D, all four methods improve under both LDS targets, with gains ranging from $1.93$ to $14.57$ percentage points.
The improvements are particularly pronounced for predicted-noise deviation, where LDS increases by $10.41$--$14.57$ percentage points and improves on 90--100 of the 100 queries for each method.

On CelebA, all four methods improve on the loss target, with gains ranging from $3.05$ to $13.02$ percentage points and improvements on 66--98 of the 100 queries.
For predicted-noise deviation, PINT, TracInCP, and Diffusion-ReTrac also improve significantly.
The only exception is GAS, whose mean LDS decreases from $8.25$ to $6.88$, with improvements on 43 queries.
These results indicate that accounting for AdamW benefits both PINT and the baselines across the two datasets, although the gains vary by method and evaluation LDS target.

\begin{figure}[t]
    \centering
    \includegraphics[
    width=1\linewidth,
    height=0.6\linewidth]{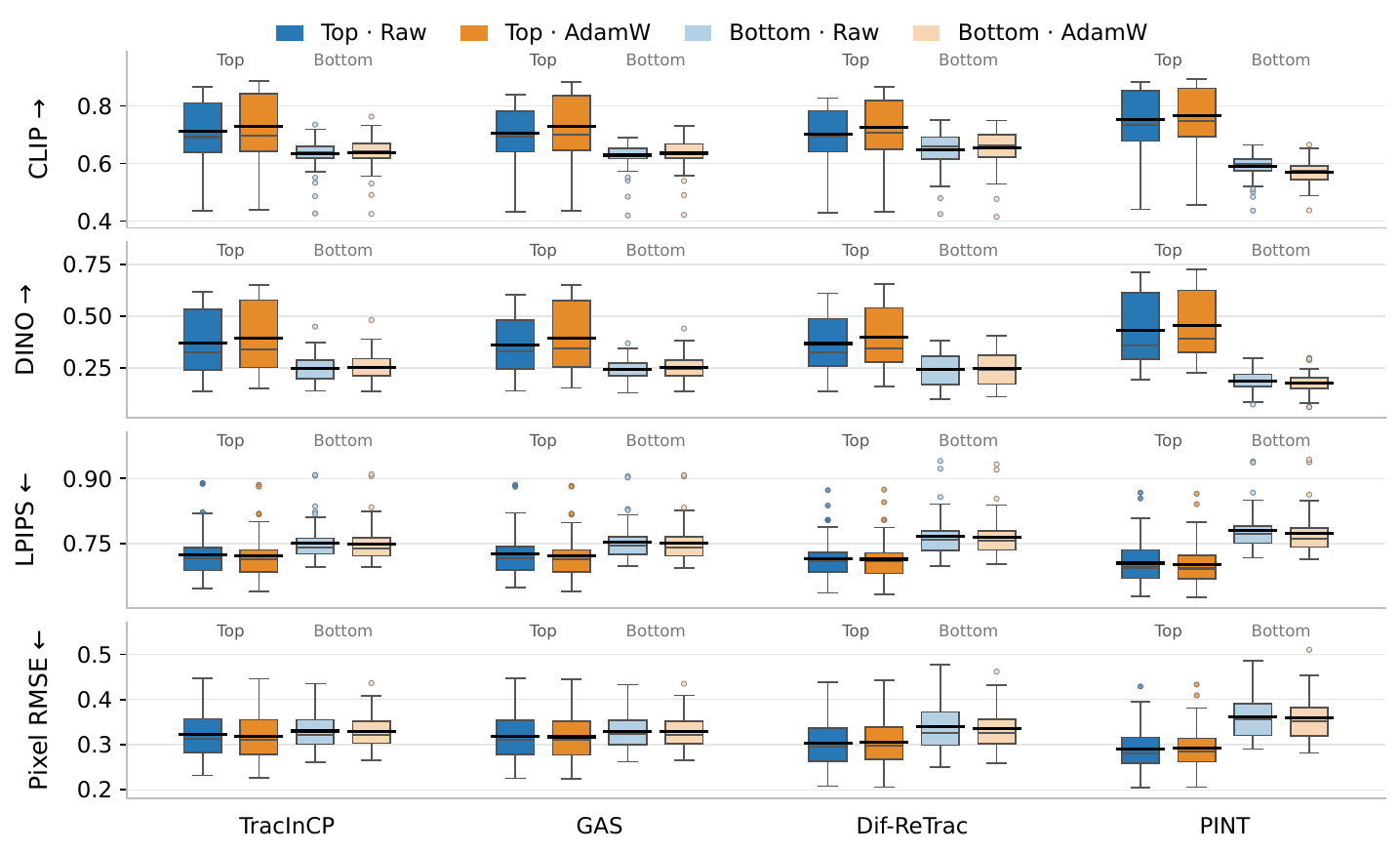}
    \caption{
    Similarity comparison of top-500 and bottom-500 attributed training samples to query endpoints across 60 queries under Raw and AdamW on ArtBench2.
    Black and gray lines indicate means and medians, respectively.
    Boxes show the interquartile range (IQR), whiskers extend to the most extreme observations within 1.5 IQR of the box edges, with points beyond as outliers. 
    \textbf{Top-500 samples are more similar to query endpoints on average than bottom-500 samples across all four metrics, for every method under both Raw and AdamW.}
    }
    \label{fig:artbench_top_bottom_sanity}
\end{figure}

\begin{table*}[t]
\centering
\caption{
Raw-to-AdamW comparisons over 60 queries.
Improve counts queries with improved similarity;
green upward and red downward arrows indicate improvement and deterioration in the mean, respectively.
$p$-values are from one-sided paired $t$-tests with 59 degrees of freedom, testing null hypothesis $H_0:\mathbb{E}[d_q]\leq0$,
where $d_q$ is AdamW minus Raw for CLIP/DINO and Raw minus AdamW for LPIPS/Pixel RMSE. \textbf{AdamW-aware variants generally improve CLIP, DINO, and LPIPS similarity across methods and subset sizes on both datasets ($p<0.01$), while pixel RMSE results are mixed on ArtBench2.}
}
\label{tab:adamw_perceptual_statistics}
\setlength{\tabcolsep}{4pt}
\resizebox{\textwidth}{!}{%
\begin{tabular}{lllcc|cc|cc|cc}
\toprule
& & &
\multicolumn{2}{c|}{CLIP}
& \multicolumn{2}{c|}{DINO}
& \multicolumn{2}{c|}{LPIPS}
& \multicolumn{2}{c}{Pixel RMSE} \\
\cmidrule(lr){4-5}\cmidrule(lr){6-7}
\cmidrule(lr){8-9}\cmidrule(lr){10-11}
Dataset & $K$ & Method
& Improve & $p$
& Improve & $p$
& Improve & $p$
& Improve & $p$ \\
\midrule
\multirow{12}{*}{CelebA}
& \multirow{4}{*}{1,000}
& TracInCP
& \imp{49} & $\ll 0.001$
& \imp{60} & $\ll 0.001$
& \imp{52} & $\ll 0.001$
& \imp{34} & $<0.001$ \\
& & GAS
& \imp{53} & $\ll 0.001$
& \imp{58} & $\ll 0.001$
& \imp{55} & $\ll 0.001$
& \imp{44} & $\ll 0.001$ \\
& & Dif-ReTrac
& \imp{55} & $\ll 0.001$
& \imp{59} & $\ll 0.001$
& \imp{59} & $\ll 0.001$
& \imp{60} & $\ll 0.001$ \\
& & PINT
& \imp{54} & $\ll 0.001$
& \imp{60} & $\ll 0.001$
& \imp{60} & $\ll 0.001$
& \imp{60} & $\ll 0.001$ \\
\cmidrule(lr){2-11}
& \multirow{4}{*}{500}
& TracInCP
& \imp{52} & $\ll 0.001$
& \imp{59} & $\ll 0.001$
& \imp{53} & $\ll 0.001$
& \imp{41} & $<0.001$ \\
& & GAS
& \imp{57} & $\ll 0.001$
& \imp{57} & $\ll 0.001$
& \imp{56} & $\ll 0.001$
& \imp{42} & $\ll 0.001$ \\
& & Dif-ReTrac
& \imp{58} & $\ll 0.001$
& \imp{60} & $\ll 0.001$
& \imp{60} & $\ll 0.001$
& \imp{60} & $\ll 0.001$ \\
& & PINT
& \imp{49} & $\ll 0.001$
& \imp{60} & $\ll 0.001$
& \imp{60} & $\ll 0.001$
& \imp{60} & $\ll 0.001$ \\
\cmidrule(lr){2-11}
& \multirow{4}{*}{100}
& TracInCP
& \imp{48} & $\ll 0.001$
& \imp{59} & $\ll 0.001$
& \imp{57} & $\ll 0.001$
& \imp{45} & $\ll 0.001$ \\
& & GAS
& \imp{50} & $\ll 0.001$
& \imp{56} & $\ll 0.001$
& \imp{53} & $\ll 0.001$
& \imp{38} & $<0.01$ \\
& & Dif-ReTrac
& \imp{42} & $\ll 0.001$
& \imp{59} & $\ll 0.001$
& \imp{60} & $\ll 0.001$
& \imp{60} & $\ll 0.001$ \\
& & PINT
& \imp{44} & $<0.001$
& \imp{60} & $\ll 0.001$
& \imp{60} & $\ll 0.001$
& \imp{60} & $\ll 0.001$ \\
\midrule
\multirow{12}{*}{ArtBench2}
& \multirow{4}{*}{1,000}
& TracInCP
& \imp{59} & $\ll 0.001$
& \imp{57} & $\ll 0.001$
& \imp{54} & $\ll 0.001$
& \imp{51} & $\ll 0.001$ \\
& & GAS
& \imp{50} & $\ll 0.001$
& \imp{53} & $\ll 0.001$
& \imp{52} & $\ll 0.001$
& \imp{36} & $0.0111$ \\
& & Dif-ReTrac
& \imp{59} & $\ll 0.001$
& \imp{57} & $\ll 0.001$
& \imp{35} & $<0.01$
& \dec{12} & $1.000$ \\
& & PINT
& \imp{60} & $\ll 0.001$
& \imp{60} & $\ll 0.001$
& \imp{40} & $<0.001$
& \dec{15} & $0.995$ \\
\cmidrule(lr){2-11}
& \multirow{4}{*}{500}
& TracInCP
& \imp{59} & $\ll 0.001$
& \imp{59} & $\ll 0.001$
& \imp{58} & $\ll 0.001$
& \imp{54} & $\ll 0.001$ \\
& & GAS
& \imp{51} & $\ll 0.001$
& \imp{53} & $\ll 0.001$
& \imp{51} & $\ll 0.001$
& \imp{34} & $0.135$ \\
& & Dif-ReTrac
& \imp{59} & $\ll 0.001$
& \imp{58} & $\ll 0.001$
& \imp{37} & $<0.01$
& \dec{21} & $1.000$ \\
& & PINT
& \imp{60} & $\ll 0.001$
& \imp{60} & $\ll 0.001$
& \imp{37} & $<0.001$
& \dec{13} & $0.994$ \\
\cmidrule(lr){2-11}
& \multirow{4}{*}{100}
& TracInCP
& \imp{59} & $\ll 0.001$
& \imp{58} & $\ll 0.001$
& \imp{53} & $\ll 0.001$
& \imp{52} & $\ll 0.001$ \\
& & GAS
& \imp{49} & $\ll 0.001$
& \imp{51} & $\ll 0.001$
& \imp{51} & $\ll 0.001$
& \dec{28} & $0.869$ \\
& & Dif-ReTrac
& \imp{59} & $\ll 0.001$
& \imp{60} & $\ll 0.001$
& \imp{33} & $0.0394$
& \dec{17} & $1.000$ \\
& & PINT
& \imp{57} & $\ll 0.001$
& \imp{59} & $\ll 0.001$
& \imp{45} & $\ll 0.001$
& \dec{18} & $0.966$ \\
\bottomrule
\end{tabular}%
}
\end{table*}

\paragraph{Perceptual Similarity of Attributed Samples.}
Motivated by prior work examining the visual relationship between generated queries and attributed training samples \citep{xie2024dataattributiondiffusionmodels,wang2023evaluatingdataattributiontexttoimage},
we first conduct a sanity check comparing the top-500 and bottom-500 attributed training samples on 60 queries of ArtBench2 using CLIP~\citep{radford2021learningtransferablevisualmodels}, DINO~\citep{caron2021emergingpropertiesselfsupervisedvision}, LPIPS~\citep{zhang2018unreasonableeffectivenessdeepfeatures}, and pixel RMSE.
As shown in Figure~\ref{fig:artbench_top_bottom_sanity}, the top-500 samples are more similar to the generated query endpoints on average across all four metrics, for every method under both Raw and AdamW.
This indicates that samples ranked as more influential tend to resemble the generated outputs more closely.

We then examine how the AdamW-aware variants affect the similarity between query endpoints and their top-ranked training samples, using the same 60 queries per dataset as in the top-$K$ evaluation on CelebA and ArtBench2.

\Cref{tab:adamw_perceptual_statistics} shows that the AdamW-aware variants improve CLIP, DINO, and LPIPS scores across all methods and $K\in\{100,500,1000\}$ on both datasets.
Pixel RMSE also improves consistently on CelebA, but shows mixed results on ArtBench2. This may be due to the diversity of subjects and compositions in ArtBench2, whereas CelebA contains only face images.
Moreover, the paired tests in the same table indicate that nearly all improvements are statistically significant at the $0.01$ level.
These results suggest that accounting for AdamW generally yields top-ranked training samples that more closely resemble the generated queries.

\begin{table}[t]
\centering
\small
\caption{$p$-values from one-sided paired $t$-tests comparing the LDS of PINT with each baseline over 100 queries per dataset.
The Loss and Predicted-noise deviation column groups report results for the corresponding LDS targets.
Each test uses 99 degrees of freedom and tests the null hypothesis $H_0:\mathbb{E}[\mathrm{LDS}_{\mathrm{PINT}} -\mathrm{LDS}_{\mathrm{baseline}}]\leq 0$.
\textbf{AdamW PINT achieves significantly higher LDS than every evaluated baseline configuration across all three datasets and both LDS targets ($p<0.01$).}
}
\label{tab:lds_pvalues_all_datasets}
\setlength{\tabcolsep}{4pt}
\begin{tabular}{lllcc|cc}
\toprule
& & & \multicolumn{2}{c|}{Loss}
& \multicolumn{2}{c}{Predicted-noise deviation} \\
\cmidrule(lr){4-5}\cmidrule(lr){6-7}
Dataset & Baseline & Variant
& PINT Raw & PINT AdamW & PINT Raw & PINT AdamW \\
\midrule
\multirow{6}{*}{$3\times3$ Toy}
& TracInCP & Raw
& $0.00011$ & $\ll 0.0001$
& $\ll 0.0001$ & $\ll 0.0001$ \\
& GAS & Raw
& $\ll 0.0001$ & $\ll 0.0001$
& $\ll 0.0001$ & $\ll 0.0001$ \\
& ReTrac & Raw
& $\ll 0.0001$ & $\ll 0.0001$
& $\ll 0.0001$ & $\ll 0.0001$ \\
\cmidrule(lr){2-7}
& TracInCP & AdamW
& \textcolor{black!30}{$<0.0001$} & $\ll 0.0001$
& \textcolor{black!30}{$\ll 0.0001$} & $\ll 0.0001$ \\
& GAS & AdamW
& \textcolor{black!30}{$\ll 0.0001$} & $\ll 0.0001$
& \textcolor{black!30}{$\ll 0.0001$} & $\ll 0.0001$ \\
& ReTrac & AdamW
& \textcolor{black!30}{$\ll 0.0001$} & $\ll 0.0001$
& \textcolor{black!30}{$\ll 0.0001$} & $\ll 0.0001$ \\
\midrule
\multirow{6}{*}{Shapes3D}
& TracInCP & Raw
& $\ll 0.0001$ & $\ll 0.0001$
& $\ll 0.0001$ & $\ll 0.0001$ \\
& GAS & Raw
& $0.00019$ & $\ll 0.0001$
& $\ll 0.0001$ & $\ll 0.0001$ \\
& ReTrac & Raw
& $\ll 0.0001$ & $\ll 0.0001$
& $\ll 0.0001$ & $\ll 0.0001$ \\
\cmidrule(lr){2-7}
& TracInCP & AdamW
& \textcolor{black!30}{$0.01791$} & $\ll 0.0001$
& \textcolor{black!30}{$0.99955$} & $\ll 0.0001$ \\
& GAS & AdamW
& \textcolor{black!30}{$0.14689$} & $\ll 0.0001$
& \textcolor{black!30}{$1.00000$} & $\ll 0.0001$ \\
& ReTrac & AdamW
& \textcolor{black!30}{$0.00015$} & $\ll 0.0001$
& \textcolor{black!30}{$0.00163$} & $\ll 0.0001$ \\
\midrule
\multirow{6}{*}{CelebA}
& TracInCP & Raw
& $\ll 0.0001$ & $\ll 0.0001$
& $\ll 0.0001$ & $\ll 0.0001$ \\
& GAS & Raw
& $0.35062$ & $\ll 0.0001$
& $<0.0001$ & $\ll 0.0001$ \\
& ReTrac & Raw
& $\ll 0.0001$ & $\ll 0.0001$
& $\ll 0.0001$ & $\ll 0.0001$ \\
\cmidrule(lr){2-7}
& TracInCP & AdamW
& \textcolor{black!30}{$0.99970$} & $\ll 0.0001$
& \textcolor{black!30}{$\ll 0.0001$} & $\ll 0.0001$ \\
& GAS & AdamW
& \textcolor{black!30}{$0.99684$} & $\ll 0.0001$
& \textcolor{black!30}{$\ll 0.0001$} & $\ll 0.0001$ \\
& ReTrac & AdamW
& \textcolor{black!30}{$\ll 0.0001$} & $\ll 0.0001$
& \textcolor{black!30}{$\ll 0.0001$} & $\ll 0.0001$ \\
\bottomrule
\end{tabular}
\end{table}

\begin{table}[t]
\centering
\small
\caption{$p$-values from one-sided paired $t$ tests comparing PINT with each baseline over 60 queries per dataset, with 59 degrees of freedom.
The null hypothesis is $H_0:\mathbb{E}[\Delta_{\mathrm{PINT}} -\Delta_{\mathrm{baseline}}]\leq 0$, where $\Delta$ denotes the counterfactual deviation measured by each metric.
\textbf{PINT-selected subsets produce significantly larger counterfactual deviations than all baselines across both datasets and all five metrics ($p<0.01$).} }
\label{tab:topk_pvalues}
\setlength{\tabcolsep}{4pt}
\begin{tabular}{llccccc}
\toprule
Dataset & Baseline & Endpoint MSE & Trajectory MSE
& CLIP distance & LPIPS & DINO distance \\
\midrule
\multirow{4}{*}{CelebA}
& TracInCP
& $1.391\times10^{-7}$ & $2.948\times10^{-7}$ & $3.80\times10^{-9}$
& $5.90\times10^{-9}$ & $2.20\times10^{-9}$ \\
& GAS
& $1.30\times10^{-9}$ & $1.60\times10^{-9}$ & $2.14\times10^{-8}$
& $5.09\times10^{-8}$ & $1.50\times10^{-8}$ \\
& Diffusion-ReTrac
& $2.024\times10^{-7}$ & $3.178\times10^{-7}$ & $1.00\times10^{-10}$
& $1.48\times10^{-8}$ & $1.10\times10^{-9}$ \\
& Random
& $2.00\times10^{-10}$ & $2.00\times10^{-10}$ & $<10^{-10}$
& $7.00\times10^{-10}$ & $1.00\times10^{-10}$ \\
\midrule
\multirow{4}{*}{ArtBench2}
& TracInCP
& $<10^{-10}$ & $<10^{-10}$ & $4.10\times10^{-9}$
& $<10^{-10}$ & $<10^{-10}$ \\
& GAS
& $<10^{-10}$ & $<10^{-10}$ & $1.54\times10^{-8}$
& $<10^{-10}$ & $<10^{-10}$ \\
& Diffusion-ReTrac
& $1.08\times10^{-8}$ & $<10^{-10}$ & $2.839\times10^{-7}$
& $<10^{-10}$ & $9.20\times10^{-9}$ \\
& Random
& $<10^{-10}$ & $<10^{-10}$ & $6.00\times10^{-10}$
& $<10^{-10}$ & $<10^{-10}$ \\
\bottomrule
\end{tabular}
\end{table}

\subsection{Statistical Significance of Experimental Results}
\label{app:statistical_result}
\paragraph{LDS.}
\Cref{tab:lds_pvalues_all_datasets} shows that AdamW-aware PINT achieves significantly higher LDS than every baseline under both Raw and AdamW, across all three datasets and both evaluation targets ($p<0.01$).
Although its advantages are less consistent against AdamW-aware baselines, Raw PINT also outperforms the Raw baselines in most comparisons.

\paragraph{Top-$K$ Removal.}
\Cref{tab:topk_pvalues} shows that removing samples selected by PINT produces significantly larger counterfactual deviations than removing samples selected by any baseline or at random.
This holds across both datasets and all five metrics ($p<0.01$), supporting PINT's ability to identify samples with greater collective influence on the generated queries.

\subsection{Counterfactual Visualization}
\label{subsec:conterfactual_vis}
\begin{figure*}[p]
    \centering
    \begin{tikzpicture}
        \node[inner sep=0] (bottom) {
            \includegraphics[
                width=0.78\textwidth,
                trim=0 19.7cm 0 0,
                clip
            ]{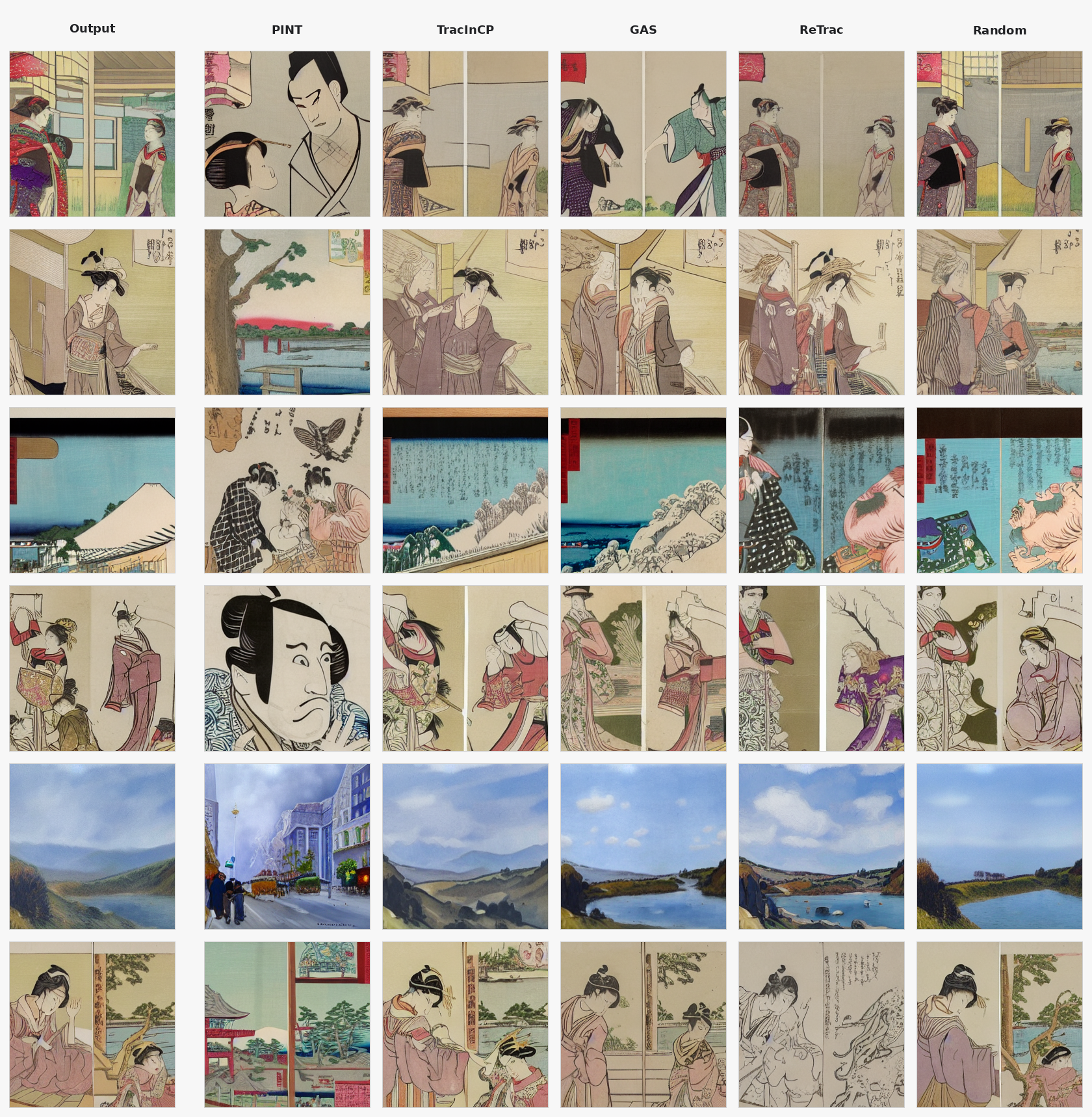}
        };
        \node[inner sep=0, anchor=south]
        at ([yshift=-5mm]bottom.north) {
            \includegraphics[
                width=0.78\textwidth,
                trim=0 0 0 1cm,
                clip
            ]{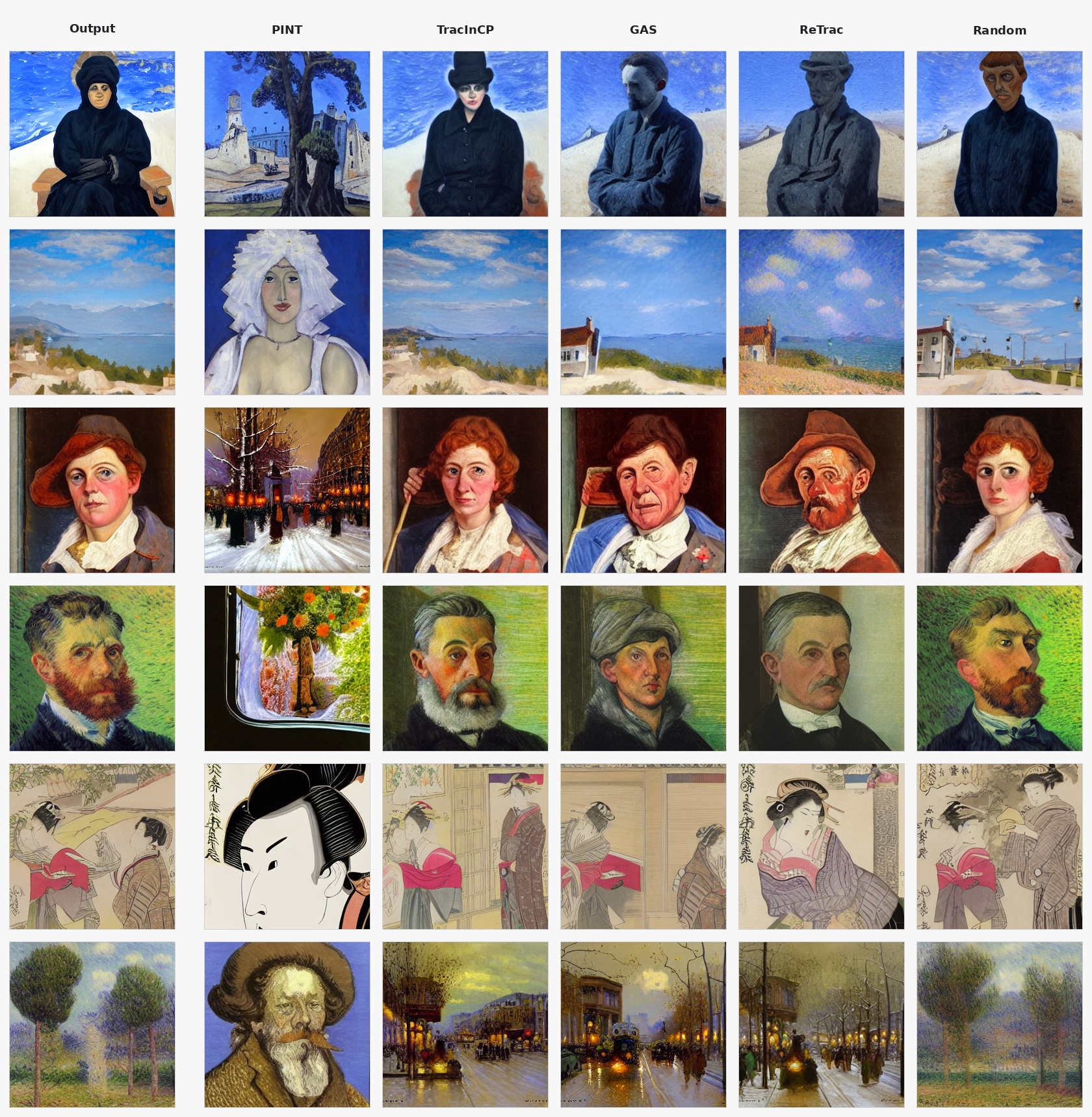}
        };
    \end{tikzpicture}
    \caption{
    Counterfactual visualization on ArtBench2.
    For each attribution method, we remove the 1,000 training samples with the highest attribution scores and retrain the model using the same training settings.
    Each query is then regenerated using the same initial noise and query settings as the original generation.
    \textbf{Removing PINT-selected samples produces larger visual changes than removing samples selected by the baselines.}
    }
    \label{fig:counterfactual_artbench2}
\end{figure*}

We provide several examples from the counterfactual top-$K$ removal evaluation in
\Cref{subsubsec:counterfactual_topk_removal_evaluation}.
As shown in \Cref{fig:counterfactual_artbench2}, removing the samples selected by PINT leads to larger visual changes from the original generation outputs than removing those selected by the other methods, with changes to the main subject in several examples.
These examples support PINT's ability to identify training samples with greater influence on the generated results.

\clearpage
\clearpage

%% file: appendices/11_motivating.tex
\section{Motivating Example}
\label{app:motivating_example}

\label{sec:motivating_example}
\begin{figure}[t]
    \centering
    \includegraphics[width=\linewidth]{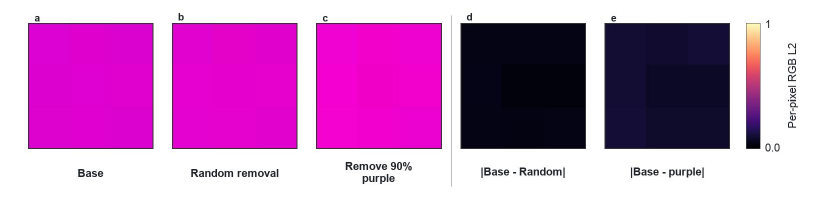}
    \caption{
    Generated endpoints under the same initial noise and
    conditioning query.
    The three panels on the left show the outputs of \emph{Base},
    \emph{Random removal}, and \emph{Purple removal}.
    The two panels on the right show per-pixel RGB $\ell_2$
    differences from \emph{Base}.
    \textbf{All three endpoints remain visually similar.}
    }
    \label{fig:motivating_endpoints}
\end{figure}

\begin{figure*}[t]
    \centering
    \begin{minipage}[c]{0.26\textwidth}
        \centering
        \includegraphics[width=\linewidth,height=5.6cm]{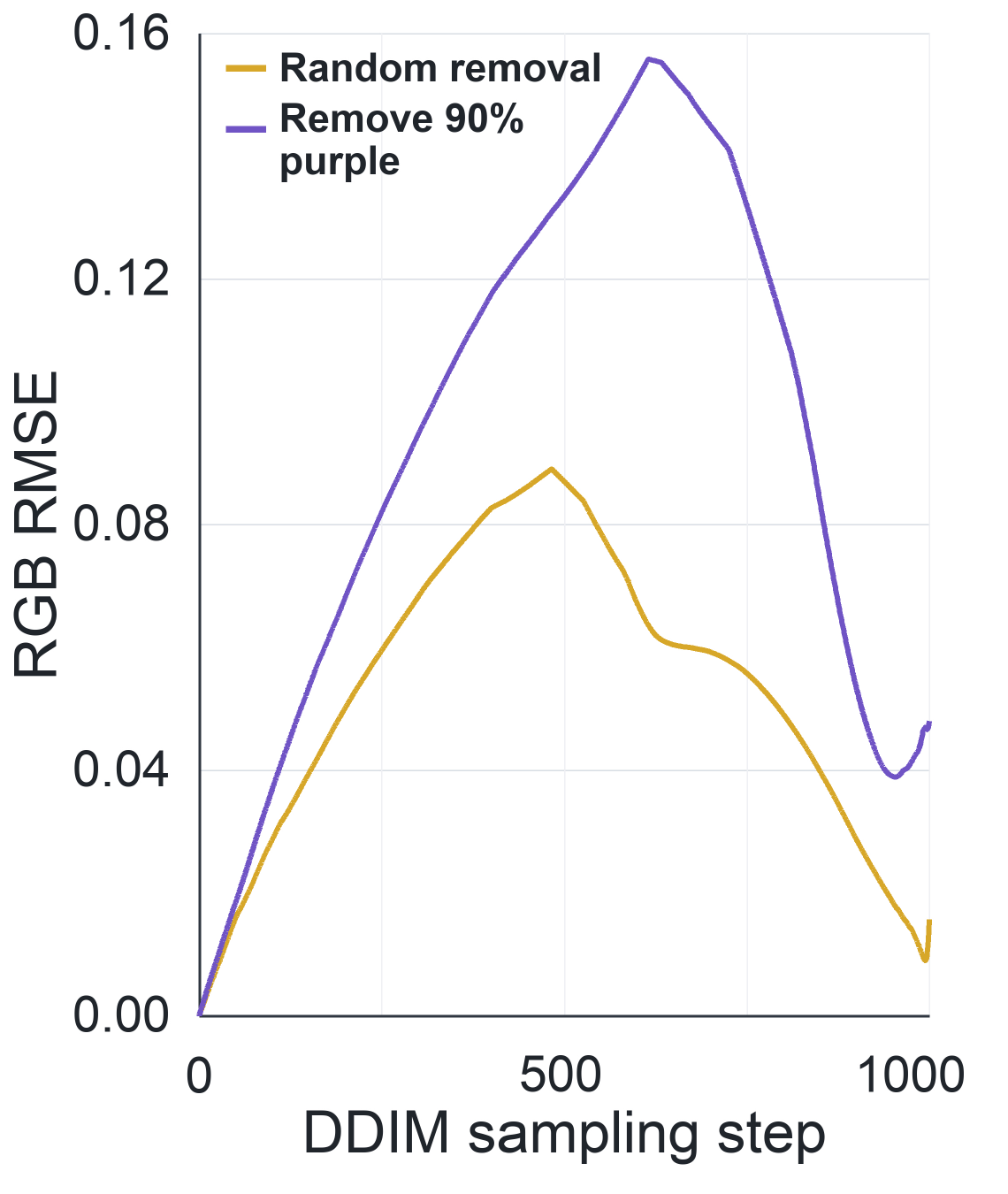}
    \end{minipage}%
    \hspace{-0.0112\textwidth}%
    \begin{minipage}[c]{0.7512\textwidth}
        \centering
        \includegraphics[width=1.04\linewidth,height=6.5cm]{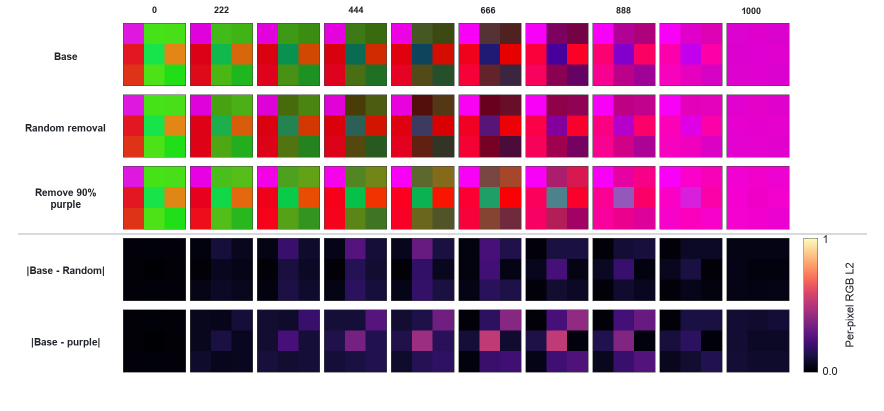}
    \end{minipage}
    \caption{
    Left: 
    RGB RMSE between each removal model's intermediate states and those of \emph{Base}.
    Right: intermediate images at selected sampling steps and their per-pixel RGB $\ell_2$ differences from \emph{Base}.
    \textbf{\emph{Purple removal} produces larger deviations over most of the trajectory.}
    }
    \label{fig:motivating_trajectories}
\end{figure*}

We present a controlled example showing that two training-data removal interventions can produce nearly identical training losses on a fixed reference image and visually similar generated endpoints, while causing different deviations from the original denoising
trajectory.

We use the same 3$\times$3 Pixel Toy dataset from our experiments, which contains 50,000 images.
Each image is described using 23 labels:
nine shape labels, seven background-color labels, and seven shape-color labels.
For this example, we condition generation only on background-color labels, using the query $\{\texttt{background\_red},\texttt{background\_blue},\texttt{background\_purple}\}$.

We compare three models:
a \emph{Base} model trained on the full dataset,
a \emph{Purple removal} model retrained after removing 90\% of the training samples carrying the \texttt{background\_purple} label,
and a \emph{Random removal} model retrained after removing the same number of randomly selected training samples.
We then generate images from all three models using the same initial noise, query, and DDIM sampling settings.

We first evaluate the training loss of the fixed reference image generated by \emph{Base} under all three models.
The resulting losses are $0.03330$ for \emph{Base}, $0.02793$ for \emph{Random removal}, and $0.02795$ for \emph{Purple removal}.
The two removal models differ by only approximately $2.5\times10^{-5}$ before rounding.
Thus, this loss comparison does not reveal a larger effect from removing samples carrying the \texttt{background\_purple} label. The generated endpoints also remain visually similar across the three models, as shown in \Cref{fig:motivating_endpoints}.

The intermediate denoising states, however, reveal a clearer distinction between the two interventions.
As shown in \Cref{fig:motivating_trajectories},
\emph{Purple removal} produces larger deviations from the \emph{Base} trajectory over most of the sampling process.
Its RGB RMSE reaches approximately $0.16$, whereas the corresponding maximum for \emph{Random removal} is approximately $0.09$.
The intermediate images further illustrate how these trajectories diverge before arriving at visually similar endpoints.

These results show that training loss and endpoint similarity alone
may not fully reflect changes in the denoising process.
As predicted noise determines the denoising trajectory, this example provides further motivation for using differences in predicted-noise behavior as the attribution target in this work.